\documentclass{article}

\usepackage{microtype}
\usepackage{graphicx}
\usepackage{subcaption}
\usepackage{booktabs}
\usepackage{multirow}
\usepackage{makecell}
\usepackage[table]{xcolor}
\usepackage{arydshln}
\usepackage{placeins}
\usepackage{hyperref}

\usepackage[preprint]{icml2026}
\hypersetup{pdfsubject={}}

\usepackage{amsmath}
\usepackage{amssymb}
\usepackage{mathtools}
\usepackage{amsthm}
\newtheorem{proposition}{Proposition}
\usepackage[capitalize,noabbrev]{cleveref}
\usepackage{algorithm}
\usepackage{algorithmic}

\newcommand{\ours}{SinkRound}
\newcommand{\xin}{\mathbf{x}^{\mathrm{in}}}
\newcommand{\R}{\mathbb{R}}
\newcommand{\Q}{\mathcal{Q}}
\newcommand{\KL}{\mathrm{KL}}

\icmltitlerunning{Round the Sink, Not the Basis: Learned Sink Rounding for Low-Bit LLMs}

\begin{document}

\twocolumn[
  \icmltitle{Round the Sink, Not the Basis:\texorpdfstring{\\}{ }Learned Sink Rounding for Low-Bit LLM Quantization}

  \icmlsetsymbol{corr}{*}
  \begin{icmlauthorlist}
    \icmlauthor{Yongkang Yang}{ustc}
    \icmlauthor{Yi Liu}{cuhk}
    \icmlauthor{Yangrong Hu}{polyu}
    \icmlauthor{Peijie Dong}{hkustgz} \par\vspace{2pt}
    \icmlauthor{Angqing Jiang}{ustc}
    \icmlauthor{Zhiyuan Fan}{pku}
    \icmlauthor{Zhao Zhang}{pku}
    \icmlauthor{Hong Zhang}{ustc,corr}
  \end{icmlauthorlist}
  \icmlaffiliation{ustc}{University of Science and Technology of China}
  \icmlaffiliation{cuhk}{The Chinese University of Hong Kong}
  \icmlaffiliation{polyu}{The Hong Kong Polytechnic University}
  \icmlaffiliation{hkustgz}{The Hong Kong University of Science and Technology (Guangzhou)}
  \icmlaffiliation{pku}{Peking University}
  \icmlcorrespondingauthor{Yongkang Yang}{yyki\_1@mail.ustc.edu.cn}

  \icmlkeywords{Quantization, Large Language Models, Post-Training Quantization, Attention Sink}
  \vskip 0.16in
]

\printAffiliationsAndNotice{\textsuperscript{*}Corresponding author.}

\begin{abstract}
Post-training quantization (PTQ) is widely adopted to reduce the memory and inference cost
of large language models (LLMs) at low bit widths.
Although learned orthogonal rotations preserve low-bit accuracy far better than fixed
Hadamard transforms, what these dense transformations actually learn remains poorly
understood.
Through bidirectional attribution across architectures, bit widths, and methods, we find
that a global rotation acts primarily on a single nearly input-invariant position, the
\emph{attention sink}, effectively selecting static discrete codes.
Moreover, keeping this sink in full precision is suboptimal, because learned low-bit codes
broadcast a reusable key-value shift through attention to offset downstream quantization
drift.
Based on this insight, we propose \ours{}, which retains a training-free Hadamard rotation
and learns static per-channel rounding offsets for the sink token by minimizing output KL
divergence.
\ours{} keeps all quantized values on the standard integer grid without additional
decode-time operations and reduces calibration compute by over an order of magnitude
compared to end-to-end learned rotations.
Across eight LLMs from four families, \ours{} outperforms learned-rotation baselines on
most 3-bit (W3A3KV3) benchmarks, maintains strong 4-bit accuracy, and combines with
smooth-scaling transforms for further gains.
\end{abstract}

\section{Introduction}\label{sec:intro}

Post-training quantization compresses the weights, activations, and key-value caches of large
language models (LLMs) into low-bit formats, reducing memory traffic and enabling integer
matrix multiplication~\citep{gptq,awq,smoothquant}. A primary bottleneck in joint
weight-activation quantization is activation outliers, which stretch the dynamic range and
degrade low-bit precision~\citep{llmint8,massive}. Fixed randomized Hadamard rotations
effectively disperse these outliers at 4 bits without altering the full-precision
output~\citep{quarot}, but accuracy still degrades sharply at ultra-low bit widths such as
3-bit (W3A3KV3).

To address this degradation, recent methods optimize orthogonal or affine transforms end to
end~\citep{spinquant,ostquant,flatquant,respinquant}, or approximate them with structured and
layer-wise variants to reduce calibration cost~\citep{dartquant,butterflyquant,thinq}. Despite
these differences, existing methods share one design: they optimize dense global or layer-wise
bases with millions of parameters and apply them uniformly to \emph{all} tokens in the
sequence. However, the actual source of their gains remains poorly understood, as prior work
has largely assumed that learned rotations improve quantization broadly across tokens.

\begin{figure*}[t]
\centering
\includegraphics[width=\textwidth]{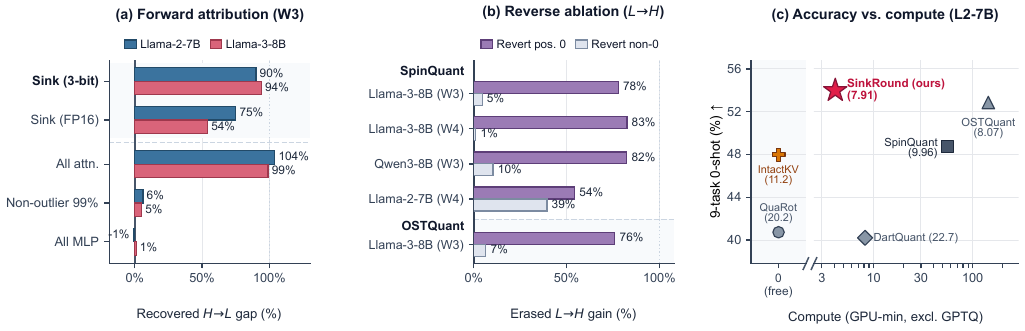}
\caption{\textbf{(a) Forward attribution (W3A3KV3):} With weights fixed in the Hadamard basis,
quantizing only position~0's attention input in SpinQuant's basis restores 90--94\% of the
log-perplexity gap, versus $\le 6\%$ for the remaining 99\% non-outlier tokens and $\approx 1\%$
for MLP inputs; keeping position~0 exact in FP16 restores only 54--75\%.
\textbf{(b) Reverse ablation ($L\!\to\!H$):} Reverting only position~0 on the full learned
model erases 54--83\% of the learned-basis gain across architectures, bit widths, and rotation
methods (SpinQuant and OSTQuant), whereas reverting all other 2,047 tokens loses only 1--10\%
on Llama-3-8B and Qwen3-8B.
\textbf{(c) Accuracy vs.\ calibration compute} on Llama-2-7B W3A3KV3 (parentheses show
WikiText-2 perplexity; GPU-min excl.\ GPTQ). \ours{} reaches 54.0\% zero-shot accuracy in 4.1
single-GPU minutes ($13.5\times$ less compute than SpinQuant; $35\times$ less than OSTQuant).}
\label{fig:overview}
\end{figure*}

To understand the source of these gains, we perform bidirectional attribution across
architectures, bit widths, and rotation methods, finding that a learned rotation acts primarily
on a single token (\cref{fig:overview}a--b). Specifically, we fix the
quantized weights and switch only the first token's attention input (the \emph{attention sink})
to the learned basis, restoring 88--96\% of the log-perplexity gap on Llama-2 W3, Llama-3, and
Qwen3. In contrast, MLP inputs and the remaining 99\% non-outlier tokens contribute at most
6\%. In the reverse direction, reverting only position~0 on the full learned model erases
76--83\% of the gain on Llama-3 and Qwen3. Two properties explain this concentration:
subsequent tokens attend heavily to position~0~\citep{streamingllm,massive}, and beyond the
earliest layers the sink state is nearly invariant across inputs regardless of the opening
token. Therefore, optimizing a dense orthogonal matrix on this nearly constant vector
effectively selects static discrete grid codes.

Moreover, keeping position~0 exact in FP16 yields substantially worse perplexity than learned
3-bit quantization (\cref{fig:overview}a). Because subsequent tokens attend heavily to the
sink, perturbing its cached key and value broadcasts a shared shift across the sequence. At 3
bits, rounding the sink to a neighboring grid point injects a shift that cancels quantization
error from weights and ordinary tokens, whereas keeping the sink exact leaves this drift
uncorrected. Consequently, strong low-bit accuracy requires optimizing the sink's discrete
representation for end-to-end output quality rather than simply preserving its exact value.

Based on these findings, we propose \ours{}, a lightweight method that keeps a training-free
Hadamard rotation and standard GPTQ weights while targeting only the attention sink.
Specifically, \ours{} learns a static per-channel rounding offset for position~0 at the three
attention read sites (attention input, key cache, and value cache) from layer~2 onward. Each
offset shifts a coordinate only to neighboring points on the native low-bit grid, requiring no
mixed-precision caches or custom dequantization logic. \ours{} calibrates these offsets offline
via output KL divergence and reuses them across all inputs, avoiding orthogonal matrix
optimization and additional decode-time operations while storing under 0.4\,MB on an 8B model.

We evaluate \ours{} across eight LLMs (1B--70B) from Llama-2~\citep{llama2},
Llama-3~\citep{llama3}, Qwen3~\citep{qwen3}, and Mistral~\citep{mistral}. Paired with a fixed
Hadamard rotation, \ours{} achieves the lowest W3A3KV3 perplexity on all six Llama models and
the highest nine-task zero-shot accuracy across all 1B--13B models. On Llama-3-8B, it reaches
12.48 perplexity and improves zero-shot accuracy by 3.2 and 1.2 points over SpinQuant and
ReSpinQuant, respectively. Moreover, \ours{} maintains strong W4A4KV4 accuracy and combines
with OSTQuant for an additional +2.3 to +4.8 zero-shot points at W3A3KV3. Calibrating these
0.37M offsets on a 7B model takes 4.1 single-GPU minutes, reducing calibration compute by
$13.5\times$ and $35\times$ compared to SpinQuant and OSTQuant with $47\times$ and $59\times$
fewer parameters (\cref{fig:overview}c).

In summary, our contributions are threefold:
\begin{itemize}\setlength{\itemsep}{2pt}\setlength{\parskip}{0pt}\setlength{\topsep}{3pt}
  \item \textbf{Mechanistic attribution.} Bidirectional attribution across architectures and
  bit widths shows that learned rotations act primarily through a single nearly constant
  attention sink whose displaced discrete codes outperform exact full precision by offsetting
  downstream drift.
  \item \textbf{Method (\ours{}).} We introduce a lightweight offline sink rounding method that
  preserves standard integer quantization without orthogonal matrix optimization or additional
  decode-time operations.
  \item \textbf{Empirical results.} Experiments across four LLM families demonstrate strong
  low-bit accuracy, over an order of magnitude less calibration compute, and further gains when
  combined with smooth-scaling transforms.
\end{itemize}

\section{Related Work}\label{sec:related}

\paragraph{Rotation and equivalent transformations.}
Channel-wise activation outliers stretch dynamic ranges and degrade low-bit
quantization~\citep{llmint8}. While per-channel scaling and learnable
clipping~\citep{smoothquant,omniquant,qoq} suffice at 8 bits, they degrade sharply at 4 bits
and below. Applying incoherence processing and orthogonal rotations spreads outliers across
channels while absorbing the transform into neighboring weights~\citep{quipsharp,quarot}.
Subsequent methods optimize these transforms end to end or via distribution calibration,
including global rotations and sign
adjustments~\citep{spinquant,duquant,signrot,dartquant,ostquant,optrot,singlequant}, as well as
structured affine and layer-wise
transformations~\citep{affinequant,flatquant,butterflyquant,paroparquant,fptquant,respinquant,adaptlayer,thinq}.
While effective, these methods optimize dense bases over all tokens across the sequence.
In contrast, we show that learned rotations derive most of their low-bit gain from a single
nearly constant attention sink, enabling direct sink rounding on a fixed Hadamard basis.

\paragraph{Token-wise outliers and attention sinks.}
Beyond channel-wise outliers, LLMs exhibit massive activations concentrated on initial tokens
that attract disproportionate attention mass~\citep{massive,streamingllm,firsttoken}.
Prior quantization methods handle these positions through specialized prefixes or cache
formats: PrefixQuant~\citep{prefixquant} and CushionCache~\citep{cushioncache} prepend cached
prefix tokens to absorb outliers.
IntactKV~\citep{intactkv} retains leading pivot KV states in full precision and optionally
fine-tunes them as continuous FP16 parameters, while KV-cache quantizers preserve or rescale
sink entries~\citep{kivi,kvquant,kvsink}.
Rather than introducing FP16 cache exceptions or prepended prefix slots, \ours{} learns
discrete rounding offsets strictly on the native low-bit integer grid.

\paragraph{Learned rounding.}
AdaRound~\citep{adaround} replaces round-to-nearest with learned rounding optimized via
continuous relaxation, and subsequent works extend this framework to block-wise
reconstruction~\citep{brecq}, activation noise~\citep{qdrop}, and flexible
scales~\citep{flexround}.
However, because runtime activations vary across inputs, these methods remain restricted to
static model weights and rely on local layer-wise reconstruction.
Given position~0's invariance from layer~2 onward, \ours{} applies static learned rounding
directly to runtime attention inputs and KV caches, optimizing them via end-to-end output KL
divergence rather than local reconstruction.

\section{Anatomy of a Learned Rotation}\label{sec:analysis}

\begin{figure*}[t]
\centering
\includegraphics[width=\textwidth]{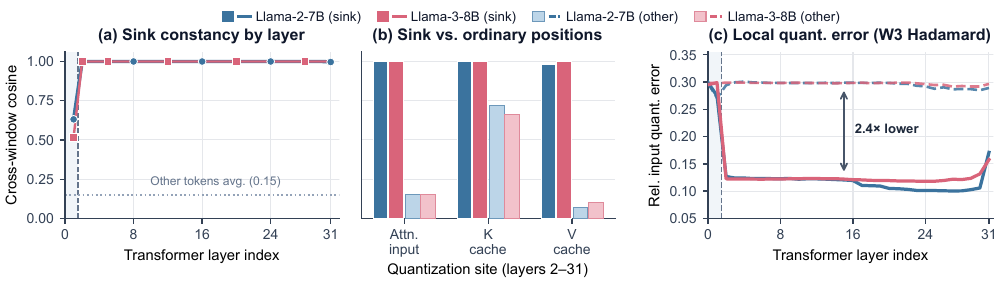}
\caption{\textbf{Attention sink properties under fixed Hadamard W3A3KV3.}
\textbf{(a)} Cross-window cosine of position~0 locks onto $\ge 0.99$ from layer~2 onward.
\textbf{(b)} Mean cross-window cosine (layers 2--31) across all three attention read sites vs.\
ordinary positions (100, 1000).
\textbf{(c)} Relative input quantization error is $>2.4\times$ lower than that of ordinary
tokens (0.10--0.12 vs.\ 0.29--0.30) from layer~2 onward.}
\label{fig:mech}
\end{figure*}

We analyze what a learned rotation accomplishes at W3A3KV3, where the gap between fixed and
learned rotations is widest. SpinQuant optimizes both the residual-stream rotation $R_1$ and
the in-block value-output rotation $R_2$. We focus our analysis on $R_1$, because replacing
$R_1$ alone accounts for virtually the entire gain over the fixed Hadamard initialization $H$.
Each intervention between $H$ and the learned model $L$ is scored by the share of the
$H\!\to\!L$ log-perplexity gap it restores, $(E_H - E_I)/(E_H - E_L)$, where $E_H$, $E_L$, and
$E_I$ denote the mean next-token negative log-likelihoods of $H$, $L$, and the intervened
model, respectively.

\subsection{Learned rotations act primarily on one constant token}\label{sec:where}\label{sec:const}

To isolate where learned rotations act, we perform bidirectional attribution between $H$ and
$L$ (\cref{fig:overview}a--b). In the forward direction ($H\!\to\!L$), we fix quantized weights
and all other activations in $H$'s coordinates, quantize only a chosen subset in $L$'s
coordinates, and map it back into the base stream. In the reverse direction ($L\!\to\!H$), we
take the full learned model $L$ with its own GPTQ weights and revert only a chosen subset back
to $H$.

Both directions show that learned rotations act primarily on position~0. On Llama-2-7B and
Llama-3-8B at W3A3KV3 (\cref{fig:overview}a), attention inputs account for virtually the
entire $H\!\to\!L$ gap whereas MLP inputs contribute almost nothing. Within attention,
position~0 alone restores 90--94\%, while the remaining 99\% non-outlier tokens restore at
most 6\%. In reverse ablation across SpinQuant and OSTQuant (\cref{fig:overview}b), reverting
\emph{only} position~0 erases 76--83\% of the learned-basis gain on Llama-3-8B and Qwen3-8B,
whereas reverting all other 2,047 tokens loses only 1--10\% (see \cref{app:attr}).

Two structural properties allow a static rotation to act primarily through position~0. First,
as an attention sink~\citep{streamingllm,massive}, it receives substantial attention mass from
subsequent tokens at each layer, broadcasting any perturbation across the sequence. Second, its
hidden state is nearly invariant to the input text. From layer~2 onward, position~0 locks onto
virtually the same vector across distinct 2048-token windows, even when it is an ordinary
opening word rather than a fixed prefix token (\cref{fig:mech}a--b). Cross-window cosine
similarity reaches 0.98--1.00 across all three attention read sites and exceeds 0.997 on short
zero-shot prompts such as PIQA and BoolQ, whereas ordinary positions agree at approximately
0.15 at the attention input.

Position~0 does not dominate because it is hard to quantize: under fixed Hadamard W3A3KV3
quantization (\cref{fig:mech}c), its relative attention-input error is more than $2.4\times$
lower than that of ordinary tokens from layer~2 onward. Meanwhile, because fixed Hadamard
already disperses outliers on ordinary tokens~\citep{quarot}, optimizing $R_1$ yields little
additional gain across those 99\% of positions. Instead, optimizing a static matrix $R_1$ on
the nearly constant sink vector from layer~2 onward effectively selects one fixed discrete grid
code per layer.

\subsection{Why displaced sink codes outperform full precision}\label{sec:fp}

A natural hypothesis is that the learned rotation simply quantizes the sink token with higher
fidelity. Under that view, keeping position~0 in full precision would upper-bound its gain.
Empirical attribution refutes this hypothesis (\cref{fig:overview}a): keeping position~0's
attention input exact restores only 54--75\% of the gap on Llama-2-7B and Llama-3-8B, well
short of the 90--94\% achieved by $L$'s 3-bit codes. The contrast is even sharper on Qwen3-8B,
where an exact FP16 sink restores only 0.5\% of the gap on WikiText-2 and $-4.0\%$ on C4.
Replacing SpinQuant's 3-bit sink with exact FP16 erases 80.8\% of its WikiText-2 gain and
92.8\% on C4 (see \cref{app:attr}). Therefore, the optimal low-bit representation of the sink
token is intentionally displaced from its exact value.

This advantage arises because subsequent tokens attend heavily to position~0, broadcasting any
perturbation to its cached key or value across the sequence. Consider a single causal head and
any token $t \ge 1$ with baseline attention weights $\alpha_{t,j}$ ($1 - \alpha_{t,0} > 0$).
We define $\mathbf{c}_t := \sum_{j=1}^t \alpha_{t,j}\mathbf{v}_j / (1 - \alpha_{t,0})$ as the
normalized non-sink context. Holding the query and non-sink keys and values fixed, perturbing
$\mathbf{k}_0 \mapsto \mathbf{k}_0 + \Delta\mathbf{k}_0$ leaves the relative weights for
$j \ge 1$ (and thus $\mathbf{c}_t$) unchanged. Perturbing $(\mathbf{k}_0, \mathbf{v}_0)$ by
$(\Delta\mathbf{k}_0, \Delta\mathbf{v}_0)$ shifts token $t$'s single-layer head output exactly
by
\begin{equation}\label{eq:attn-decomp}
  \Delta\mathbf{o}_t
  = \underbrace{\tilde{\alpha}_{t,0}\,\Delta\mathbf{v}_0}_{\text{shared directional shift}}
  + \underbrace{\Delta\alpha_{t,0}\big(\mathbf{v}_0 - \mathbf{c}_t\big)}_{\text{scalar context gate}},
\end{equation}
where $\tilde{\alpha}_{t,0}$ is the new sink attention weight and
$\Delta\alpha_{t,0} := \tilde{\alpha}_{t,0} - \alpha_{t,0}$. Therefore, a value shift
$\Delta\mathbf{v}_0$ adds a content-independent shared direction to each subsequent token,
weighted by its sink mass $\tilde{\alpha}_{t,0}$. In contrast, a key shift $\Delta\mathbf{k}_0$
only adjusts the balance between the sink value and the non-sink context $\mathbf{c}_t$.

\begin{figure*}[t]
\centering
\includegraphics[width=\textwidth]{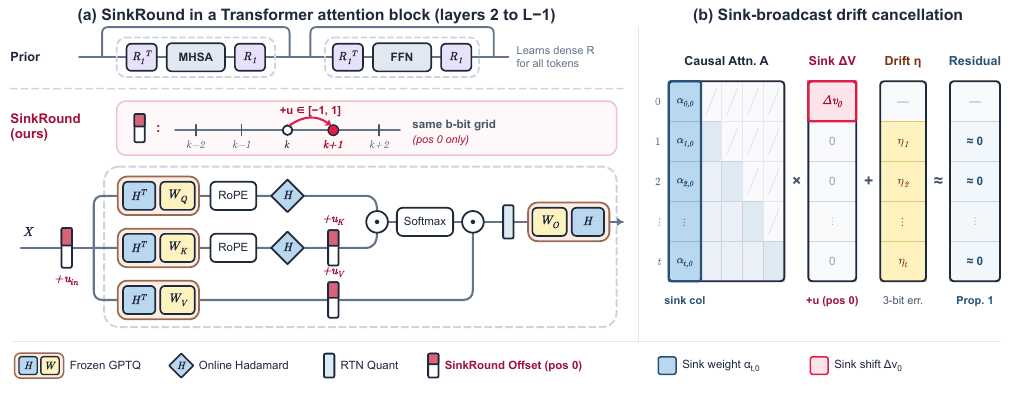}
\caption{\textbf{Overview of \ours{}.}
\textbf{(a)} Keeping fixed Hadamard rotations and frozen GPTQ weights, \ours{} adds static
per-channel rounding offsets only at position~0 across the three attention read sites in
layers $2$ to $L-1$; all other tokens and projections use standard RTN.
\textbf{(b)} Shifting position~0 to a neighboring $b$-bit integer code broadcasts a shared
counter-shift $\mathbf{A}_t\boldsymbol{\delta}$ via causal attention to cancel downstream
quantization drift $\boldsymbol{\eta}_t$ (\cref{prop:subopt}), trained end-to-end via output KL.}
\label{fig:method}
\end{figure*}

This shared shift explains why an exact sink is suboptimal once the rest of the model is
quantized. Holding attention weights and output projections fixed, we stack the sink value
shifts across heads into $\boldsymbol{\delta} \in \R^{d_{\mathrm{kv}}}$. By
\cref{eq:attn-decomp}, each subsequent token's attention output shifts linearly by
$\mathbf{A}_t\boldsymbol{\delta}$, where $\mathbf{A}_t$ applies the per-head sink weights and
output projection. We denote token $t$'s error from quantized weights and ordinary tokens at
$\boldsymbol{\delta}=\mathbf{0}$ by $\boldsymbol{\eta}_t$. Applying a shift
$\boldsymbol{\delta}$ changes this error to $\boldsymbol{\eta}_t + \mathbf{A}_t\boldsymbol{\delta}$.
Second-order KL expansion around the full-precision model~\citep{adaround,brecq} yields the
local Fisher-weighted quadratic approximation
\begin{equation}\label{eq:fisher}
  \mathcal{J}(\boldsymbol{\delta})
  := \tfrac{1}{2}\,\mathbb{E}_t\!\left[\|\boldsymbol{\eta}_t + \mathbf{A}_t\boldsymbol{\delta}\|_{\mathbf{H}_t}^2\right],
  \quad \mathbf{H}_t \succeq 0,
\end{equation}
where $\mathbf{H}_t$ pulls the logit Fisher matrix back to attention-output space. We define
the broadcast-weighted curvature $\mathbf{M} := \mathbb{E}_t[\mathbf{A}_t^\top \mathbf{H}_t \mathbf{A}_t]$
and drift alignment $\mathbf{g} := \mathbb{E}_t[\mathbf{A}_t^\top \mathbf{H}_t \boldsymbol{\eta}_t]$.

\begin{proposition}[Suboptimality of Exact Sinks and Directional Asymmetry]\label{prop:subopt}
Under the local quadratic objective in \cref{eq:fisher}:
\begin{enumerate}\setlength{\itemsep}{1pt}\setlength{\topsep}{2pt}
  \item \textbf{Exactness is suboptimal under biased drift.} Keeping the sink exact
        ($\boldsymbol{\delta}=\mathbf{0}$) minimizes $\mathcal{J}$ if and only if
        $\mathbf{g}=\mathbf{0}$. When $\mathbf{g}\neq\mathbf{0}$, the minimum-norm optimum
        $\boldsymbol{\delta}^* = -\mathbf{M}^{\dagger}\mathbf{g} \neq \mathbf{0}$ strictly
        reduces the loss by
        $\mathcal{J}(\mathbf{0}) - \mathcal{J}(\boldsymbol{\delta}^*) = \tfrac{1}{2}\mathbf{g}^\top\mathbf{M}^{\dagger}\mathbf{g} > 0$.
  \item \textbf{Asymmetry of negated and random shifts.} For any helpful shift
        $\boldsymbol{\delta}$ achieving gain
        $\Delta_+ := \mathcal{J}(\mathbf{0}) - \mathcal{J}(\boldsymbol{\delta}) > 0$, reversing
        its sign increases the loss by strictly more than the original gain:
        $\mathcal{J}(-\boldsymbol{\delta}) - \mathcal{J}(\mathbf{0}) = \Delta_+ + \boldsymbol{\delta}^\top\mathbf{M}\boldsymbol{\delta} > \Delta_+$.
        An isotropic random shift $\boldsymbol{\delta}_{\mathrm{rand}} \in \R^{d_{\mathrm{kv}}}$
        of equal norm is strictly harmful in expectation:
        $\mathbb{E}[\mathcal{J}(\boldsymbol{\delta}_{\mathrm{rand}})] - \mathcal{J}(\mathbf{0}) = \frac{\|\boldsymbol{\delta}\|_2^2}{2 d_{\mathrm{kv}}}\mathrm{tr}(\mathbf{M}) > 0$.
\end{enumerate}
\end{proposition}

We defer the proof of \cref{prop:subopt} to \cref{app:proof}. Intuitively, it yields two
testable predictions: under biased downstream drift ($\mathbf{g}\neq\mathbf{0}$), an aligned
non-zero shift reduces loss below an exact sink, whereas random or negated shifts of equal norm
strictly degrade it. Because the optimal shift depends on cross-layer downstream error, local
reconstruction cannot identify it. Therefore, we keep a fixed Hadamard rotation and learn
discrete sink codes directly via output KL divergence.

\section{\ours{}}\label{sec:method}

Building on \cref{sec:analysis}, \ours{} replaces dense rotation learning with direct code
selection on the attention sink (\cref{fig:method}). It freezes the training-free Hadamard
rotations~\citep{quarot} and GPTQ weights~\citep{gptq}, and learns static per-channel rounding
offsets applied solely to position~0.

\subsection{Sink Rounding Formulation}\label{sec:code}

Consider a standard asymmetric $b$-bit group quantizer acting on a vector $\mathbf{x} \in \R^d$
partitioned into groups of size $G$. For each group, we define the quantization step size
$s = (\max(\mathbf{x},0) - \min(\mathbf{x},0)) / (2^b - 1)$ and integer zero point
$z = \mathrm{round}(-\min(\mathbf{x},0)/s)$:
\begin{equation}\label{eq:stdq}
  \Q(\mathbf{x})
  = s\,\big(\mathrm{clamp}(\mathrm{round}(\mathbf{x}/s) + z,\, 0,\, 2^b - 1) - z\big).
\end{equation}
To select discrete sink codes that compensate for downstream quantization drift without leaving
the integer grid, we introduce a bounded per-channel offset $\mathbf{u} \in [-1,1]^d$ inside
the rounding operation, with $\mathbf{y} := \mathbf{x}/s + \mathbf{u}$:
\begin{equation}\label{eq:code}
  \Q(\mathbf{x};\mathbf{u}) = s\,\big(\mathrm{clamp}(\mathrm{round}(\mathbf{y}) + z,\, 0,\, 2^b - 1) - z\big).
\end{equation}
Setting $\mathbf{u}=\mathbf{0}$ matches standard round-to-nearest in \cref{eq:stdq}. With $s$
and $z$ fixed, $\Q(\mathbf{x};\mathbf{u}) = \Q(\mathbf{x} + s\mathbf{u}; \mathbf{0})$ acts as a
normalized bias before quantization strictly on the original $b$-bit grid. Because position~0
is nearly constant from layer~2 onward, its per-token $(s,z)$ vary little across inputs, and
the step coordinates $\mathbf{x}/s + \mathbf{u}$ remain invariant to minor scale shifts.
Therefore, \ours{} runs on unmodified low-bit GEMM kernels and KV-cache formats without
continuous biases or mixed-precision sink paths~\citep{intactkv}.

\paragraph{Target sites and layer range.}
We apply \cref{eq:code} only to position~0 at the three attention read sites seen by subsequent
tokens (\cref{fig:method}a): the shared attention input to Q/K/V, the key cache (after RoPE and
online Hadamard), and the value cache upon insertion. Projections that write only to
position~0's own residual stream remain unchanged. Following \cref{sec:const}, offsets cover
layers $2$ to $L-1$, while layers $0$--$1$ and all other tokens use standard RTN.

\subsection{End-to-End Optimization and Deployment}\label{sec:learn}

Local layer-wise reconstruction cannot capture cross-layer drift compensation
(\cref{prop:subopt}, \cref{fig:method}b). Therefore, we first absorb the fixed Hadamard
rotations into the weights and apply GPTQ, then freeze all weights and minimize forward KL
divergence on unlabeled calibration text:
\begin{equation}\label{eq:kl}
  \min_{\mathbf{u}}\;
  \mathbb{E}_{\mathbf{t}}\sum_{i}
  \KL\!\big(p_{\mathrm{FP}}(\cdot \mid \mathbf{t}_{<i})
  \,\big\|\, p_{\mathbf{u}}(\cdot \mid \mathbf{t}_{<i})\big),
\end{equation}
where $p_{\mathbf{u}}$ denotes the next-token distribution of the quantized model with offsets
$\mathbf{u}$. Quantizing the weights first keeps GPTQ independent of the offsets and allows
$\mathbf{u}$ to compensate directly for weight-quantization error.
\begin{table*}[t]
\renewcommand\arraystretch{1.02}
\centering
\caption{\textbf{Main results on six Llama models at W3A3KV3 and W4A4KV4.} Nine-task zero-shot
average ($\uparrow$) and WikiText-2 perplexity ($\downarrow$); best quantized result per column
in \textbf{bold}. Prior-method 1B--13B rows follow the unified reproduction of
\citet{respinquant}; QuaRot, DartQuant, IntactKV, and all 70B rows are run from official code
except $^\ddagger$ (\citet{ostquant}, Table~14, same nine tasks). IntactKV uses its own
\texttt{<BOS>} protocol. \ours{} reports the mean over three calibration seeds (one seed at
70B).}
\label{tab:main}
\setlength{\tabcolsep}{3.2pt}
\resizebox{\textwidth}{!}{
\begin{tabular}{@{}ll cc cc cc cc cc cc@{}}
\toprule
& & \multicolumn{2}{c}{\textbf{Llama-3.2-1B}}
  & \multicolumn{2}{c}{\textbf{Llama-3.2-3B}}
  & \multicolumn{2}{c}{\textbf{Llama-3-8B}}
  & \multicolumn{2}{c}{\textbf{Llama-2-7B}}
  & \multicolumn{2}{c}{\textbf{Llama-2-13B}}
  & \multicolumn{2}{c}{\textbf{Llama-2-70B}} \\
\cmidrule(lr){3-4}\cmidrule(lr){5-6}\cmidrule(lr){7-8}
\cmidrule(lr){9-10}\cmidrule(lr){11-12}\cmidrule(lr){13-14}
\textbf{Bits} & \textbf{Method}
  & 0-shot$^9$ $\uparrow$ & Wiki $\downarrow$
  & 0-shot$^9$ $\uparrow$ & Wiki $\downarrow$
  & 0-shot$^9$ $\uparrow$ & Wiki $\downarrow$
  & 0-shot$^9$ $\uparrow$ & Wiki $\downarrow$
  & 0-shot$^9$ $\uparrow$ & Wiki $\downarrow$
  & 0-shot$^9$ $\uparrow$ & Wiki $\downarrow$ \\
\midrule
16-16-16 & FloatingPoint & 55.75 & 9.76 & 63.44 & 7.81 & 68.05 & 6.13 & 65.08 & 5.47 & 67.77 & 4.88 & 71.54 & 3.32 \\
\midrule
\multirow{9}{*}{3-3-3}
  & RTN         & 31.62 & 1e5    & 31.28 & 2e4    & 32.71 & 8e4   & 32.56 & 2e4   & 32.59 & 1e4   & 32.07 & 5e4 \\
  & GPTQ        & 31.13 & 6e4    & 31.48 & 1e4    & 32.31 & 4e4   & 33.78 & 1e5   & 31.84 & 7e3   & 31.68 & 8e4 \\
  & QuaRot      & 32.77 & 913.12 & 31.96 & 165.16 & 33.38 & 100.88 & 40.73 & 20.16 & 44.78 & 11.19 & 61.46 & 5.77 \\
  & SpinQuant   & 35.02 & 69.70  & 42.16 & 21.05  & 48.77 & 15.07 & 49.15 & 9.69  & 55.10 & 7.36  & 63.11 & 5.25 \\
  & OSTQuant    & 35.71 & 59.71  & 41.16 & 21.27  & 47.34 & 14.29 & 48.44 & 9.53  & 56.36 & 7.10  & OOM   & OOM \\
  & DartQuant   & 31.64 & 730.03 & 33.23 & 103.01 & 36.37 & 63.68 & 40.21 & 22.68 & 43.72 & 15.50 & 61.01 & 5.55 \\
  & ReSpinQuant & 36.65 & 49.90  & 43.63 & 18.61  & 50.74 & 13.09 & 50.14 & 8.57  & 56.58 & 6.91  & --    & -- \\
  & IntactKV    & 32.73 & 342.20 & 37.38 & 42.78  & 38.89 & 37.75 & 47.98 & 11.16 & 54.79 & 8.29  & \textbf{64.97} & 5.26 \\
  & \cellcolor[HTML]{EEF3F9}\textbf{\ours{} (ours)}
    & \cellcolor[HTML]{EEF3F9}\textbf{37.56} & \cellcolor[HTML]{EEF3F9}\textbf{39.30}
    & \cellcolor[HTML]{EEF3F9}\textbf{46.60} & \cellcolor[HTML]{EEF3F9}\textbf{15.87}
    & \cellcolor[HTML]{EEF3F9}\textbf{51.97} & \cellcolor[HTML]{EEF3F9}\textbf{12.48}
    & \cellcolor[HTML]{EEF3F9}\textbf{53.98} & \cellcolor[HTML]{EEF3F9}\textbf{7.91}
    & \cellcolor[HTML]{EEF3F9}\textbf{58.13} & \cellcolor[HTML]{EEF3F9}\textbf{6.50}
    & \cellcolor[HTML]{EEF3F9}62.63 & \cellcolor[HTML]{EEF3F9}\textbf{4.84} \\
\midrule
\multirow{7}{*}{4-4-4}
  & QuaRot      & 48.01 & 14.34 & 55.62 & 10.11 & 63.49 & 7.87 & 61.97 & 6.12 & 65.68 & 5.38 & 70.14 & 3.76 \\
  & SpinQuant   & 48.35 & 13.52 & 56.78 & 9.46 & 64.53 & 7.50 & 61.60 & 5.98 & 65.58 & 5.30 & 70.57$^\ddagger$ & 3.61$^\ddagger$ \\
  & OSTQuant    & 48.80 & 13.23 & 58.67 & 9.27 & 64.35 & 7.42 & 62.32 & 5.95 & 65.41 & 5.28 & \textbf{70.84}$^\ddagger$ & \textbf{3.59}$^\ddagger$ \\
  & ReSpinQuant & 49.57 & 13.03 & 58.84 & 9.06 & 64.65 & \textbf{7.24} & 62.49 & \textbf{5.74} & 65.82 & \textbf{5.13} & -- & -- \\
  & DartQuant   & 48.75 & 14.37 & 58.98 & 9.59 & 64.35 & 7.45 & \textbf{62.72} & 5.99 & 66.06 & 5.33 & 70.20 & 3.66 \\
  & IntactKV    & 49.38 & 13.58 & 58.40 & 9.34 & 64.72 & 7.50 & 62.16 & 6.05 & \textbf{66.62} & 5.26 & 69.79 & 3.71 \\
  & \cellcolor[HTML]{EEF3F9}\textbf{\ours{} (ours)}
    & \cellcolor[HTML]{EEF3F9}\textbf{49.92} & \cellcolor[HTML]{EEF3F9}\textbf{12.57}
    & \cellcolor[HTML]{EEF3F9}\textbf{59.59} & \cellcolor[HTML]{EEF3F9}\textbf{9.00}
    & \cellcolor[HTML]{EEF3F9}\textbf{65.21} & \cellcolor[HTML]{EEF3F9}7.29
    & \cellcolor[HTML]{EEF3F9}62.29 & \cellcolor[HTML]{EEF3F9}5.89
    & \cellcolor[HTML]{EEF3F9}65.75 & \cellcolor[HTML]{EEF3F9}5.21
    & \cellcolor[HTML]{EEF3F9}69.71 & \cellcolor[HTML]{EEF3F9}3.75 \\
\bottomrule
\end{tabular}
}
\end{table*}

To differentiate through the rounding operator in \cref{eq:code}, we adopt a continuous sigmoid
relaxation~\citep{adaround}. Specifically, we parameterize $\mathbf{u} = \tanh(\mathbf{p})$
with $\mathbf{p}$ initialized at zero so that calibration starts from round-to-nearest. During
calibration, we replace $\mathrm{round}(\mathbf{y})$ in \cref{eq:code} with an annealed sigmoid
relaxation:
\begin{equation}\label{eq:softround}
  \tilde{r}_T(\mathbf{y}) = \lfloor \mathbf{y} \rfloor + \sigma\!\big(T(\mathbf{y} - \lfloor \mathbf{y} \rfloor - \tfrac{1}{2})\big),
\end{equation}
where $\lfloor \mathbf{y} \rfloor$ is detached via stop-gradient during backpropagation and the
temperature follows a geometric schedule $T_k = T_0(T_{\mathrm{end}}/T_0)^{k/K}$ from $T_0=2$
to $T_{\mathrm{end}}=40$ over $K$ steps. Once calibration finishes, we discard the relaxation
and apply exact hard rounding with the learned static offsets for all evaluations (see
\cref{app:impl}).

\paragraph{Footprint and deployment.}
Across layers $2$ to $L-1$, \ours{} learns only $(L-2)(d + 2d_{\mathrm{kv}})$ scalar offsets:
0.18M scalars (under 0.4\,MB in FP16) on GQA Llama-3-8B and 0.37M on MHA Llama-2-7B. This uses
$94\times$ fewer parameters than SpinQuant (17.3M) on Llama-3-8B ($47\times$ on Llama-2-7B) and
over $2{,}900\times$ fewer than ReSpinQuant (1091M)~\citep{respinquant}. At inference time, we
apply the offsets once to position~0 upon prefill KV-cache insertion and quantize onto the
standard $b$-bit grid, avoiding online alignment layers~\citep{respinquant}, FP16 cache
exceptions~\citep{intactkv}, and prepended prefix slots~\citep{prefixquant}. Autoregressive
decoding reads position~0 from the standard $b$-bit KV cache with no additional decode-time
operations beyond fixed Hadamard quantization under sink-retaining cache
policies~\citep{streamingllm}.

\section{Experiments}\label{sec:exp}

\subsection{Experimental Setup}

\paragraph{Models, quantization, and evaluation.}
We evaluate eight LLMs from four families: Llama-2 (7B, 13B, 70B)~\citep{llama2}, Llama-3
(8B)~\citep{llama3}, Llama-3.2 (1B, 3B) in \cref{tab:main}, plus Qwen3-8B~\citep{qwen3} and
Mistral-7B-v0.3~\citep{mistral} in \cref{tab:gen}. Following~\citet{spinquant,respinquant}, all
methods use symmetric per-channel GPTQ weights (128 WikiText-2~\citep{merity} sequences, fixed
clipping), per-token asymmetric activations, and head-wise asymmetric KV caches at W3A3KV3 and
W4A4KV4. We report 2048-token WikiText-2 perplexity and nine-task zero-shot average via
\texttt{lm-evaluation-harness} 0.4.4~\citep{lmeval} (BoolQ, PIQA, SIQA, HellaSwag, WinoGrande,
ARC-e/c, OBQA, LAMBADA~\citep{boolq,piqa,siqa,hellaswag,winogrande,arc,obqa,lambada}).

\paragraph{Baselines.}
We compare \ours{} with RTN, GPTQ~\citep{gptq}, training-free QuaRot~\citep{quarot}, learned
rotations SpinQuant~\citep{spinquant}, OSTQuant~\citep{ostquant}, DartQuant~\citep{dartquant},
and ReSpinQuant~\citep{respinquant}, plus full-precision sink preservation
IntactKV~\citep{intactkv} under official defaults (see \cref{app:impl}).

\subsection{Main Results}
\begin{table*}[t]
\renewcommand\arraystretch{1.03}
\centering
\caption{\textbf{Cross-architecture generalization on Qwen3-8B and Mistral-7B-v0.3.} Nine-task
zero-shot average ($\uparrow$) and WikiText-2 perplexity ($\downarrow$); best quantized result
per column in \textbf{bold}. All rows are run from official code with default hyperparameters in
the same evaluation pipeline; \ours{} reports the mean over three calibration seeds.}
\label{tab:gen}
\small
\setlength{\tabcolsep}{6.0pt}
\begin{tabular}{@{}l cc cc cc cc@{}}
\toprule
& \multicolumn{4}{c}{\textbf{Qwen3-8B}} & \multicolumn{4}{c}{\textbf{Mistral-7B-v0.3}} \\
\cmidrule(lr){2-5}\cmidrule(lr){6-9}
& \multicolumn{2}{c}{W3A3KV3} & \multicolumn{2}{c}{W4A4KV4}
& \multicolumn{2}{c}{W3A3KV3} & \multicolumn{2}{c}{W4A4KV4} \\
\cmidrule(lr){2-3}\cmidrule(lr){4-5}\cmidrule(lr){6-7}\cmidrule(lr){8-9}
\textbf{Method}
  & 0-shot$^9$ $\uparrow$ & Wiki $\downarrow$
  & 0-shot$^9$ $\uparrow$ & Wiki $\downarrow$
  & 0-shot$^9$ $\uparrow$ & Wiki $\downarrow$
  & 0-shot$^9$ $\uparrow$ & Wiki $\downarrow$ \\
\midrule
FloatingPoint & 66.90 & 9.73  & 66.90 & 9.73  & 68.26 & 5.35  & 68.26 & 5.35 \\
\midrule
QuaRot        & 36.18 & 52.50 & 62.04 & 11.10 & 51.17 & 10.39 & 65.69 & 5.80 \\
SpinQuant     & 39.41 & 29.86 & 61.87 & 11.14 & 56.19 & 8.01  & 66.14 & 5.66 \\
OSTQuant      & 51.27 & \textbf{14.45} & 64.41 & 10.04 & 57.24 & \textbf{7.31} & 66.48 & \textbf{5.61} \\
DartQuant     & 38.10 & 37.36 & 62.33 & 10.90 & 52.58 & 9.12  & \textbf{66.54} & 5.67 \\
\rowcolor[HTML]{EEF3F9}
\textbf{\ours{} (ours)}
  & \textbf{52.51} & 15.63
  & \textbf{65.43} & \textbf{10.01}
  & \textbf{57.93} & 7.46
  & 66.29 & 5.68 \\
\bottomrule
\end{tabular}
\end{table*}

\paragraph{W3A3KV3 performance.}
At W3A3KV3, \ours{} achieves the lowest WikiText-2 perplexity across all six Llama models and
the highest nine-task zero-shot accuracy across all 1B--13B models without learning any
rotation matrix (\cref{tab:main}). On Llama-3-8B, it reduces perplexity to 12.48 and improves
zero-shot accuracy by +3.2 points over SpinQuant and +1.2 points over ReSpinQuant. On
Llama-2-7B, it gains +3.8 points over ReSpinQuant to reach 53.98. At the 70B scale, \ours{}
reduces perplexity below both SpinQuant (4.84 vs.\ 5.25) and IntactKV (5.26), and under a
matched backbone and evaluation protocol outperforms IntactKV~\citep{intactkv} on both
zero-shot accuracy and perplexity (see \cref{app:70b}). These gains extend beyond Llama
(\cref{tab:gen}), with \ours{} attaining the highest zero-shot accuracy on both Qwen3-8B and
Mistral-7B-v0.3 (up to +13.1 points over SpinQuant). Calibrated once on 2048-token WikiText-2,
these offsets transfer zero-shot to C4 across all eight models, across \texttt{<BOS>} and
non-\texttt{<BOS>} prompts, up to 8192-token contexts, and to multi-step 5-shot GSM8K
generation (see \cref{app:c4,app:gsm8k,app:transfer}).
Three-seed variance remains small, with per-task scores reported in \cref{app:seeds,app:zs}.

\paragraph{W4A4KV4 performance.}
At W4A4KV4 (\cref{tab:main,tab:gen}), \ours{} improves upon fixed Hadamard quantization across
all 1B--13B models and achieves the best perplexity and zero-shot accuracy on Llama-3.2-1B,
Llama-3.2-3B, and Qwen3-8B. It also attains the highest zero-shot accuracy on Llama-3-8B
(65.21) and matches learned-rotation accuracy closely on Llama-2-7B/13B and Mistral-7B.

\paragraph{Orthogonality and composability.}
Applying \ours{} on top of trained baselines directly tests our \cref{sec:analysis} thesis
(\cref{tab:compose}). Stacking \ours{} onto SpinQuant yields virtually no gain over fixed
Hadamard \ours{} across Llama-2-7B, Llama-3-8B, and Qwen3-8B (with the same behavior at
W4A4KV4; see \cref{app:c4}), confirming that pure orthogonal rotation learning and sink
rounding act on the same mechanism. In contrast, \ours{} combines effectively with OSTQuant,
whose per-channel smooth scaling improves weight and ordinary-token quantization globally.
Stacking \ours{} onto OSTQuant improves W3A3KV3 zero-shot accuracy by +2.3 to +4.8 points
across all three models while further reducing WikiText-2 and C4 perplexity and nearly doubling
Qwen3-8B GSM8K accuracy (\cref{app:gsm8k}).

\begin{table}[t]
\centering
\caption{\textbf{Composability with learned transforms at W3A3KV3} (matched official runs; Wiki
PPL $\downarrow$ / 9-task zero-shot $\uparrow$; best per column in \textbf{bold}; C4 in
\cref{app:c4}). Pure orthogonal rotation (SpinQuant) is redundant with \ours{}, whereas
smooth-scaling OSTQuant combines effectively.}
\label{tab:compose}
\footnotesize
\renewcommand\arraystretch{1.04}
\setlength{\tabcolsep}{2.4pt}
\begin{tabular*}{\columnwidth}{@{\extracolsep{\fill}}l cc cc cc@{}}
\toprule
& \multicolumn{2}{c}{\textbf{Llama-2-7B}} & \multicolumn{2}{c}{\textbf{Llama-3-8B}} & \multicolumn{2}{c}{\textbf{Qwen3-8B}} \\
\cmidrule(lr){2-3}\cmidrule(lr){4-5}\cmidrule(lr){6-7}
\textbf{Method} & Wiki & 0-shot & Wiki & 0-shot & Wiki & 0-shot \\
\midrule
QuaRot + \ours{} & 7.91 & 53.98 & 12.48 & 51.97 & 15.63 & 52.51 \\
\midrule
SpinQuant        & 9.96 & 48.72 & 16.49 & 46.89 & 30.04 & 40.02 \\
\quad + \ours{}  & 7.95 & 53.02 & 12.45 & 52.38 & 15.88 & 51.60 \\
\midrule
OSTQuant         & 8.07 & 52.85 & 12.16 & 51.43 & 14.45 & 51.27 \\
\quad + \ours{}  & \textbf{7.45} & \textbf{55.12} & \textbf{10.94} & \textbf{55.59} & \textbf{13.63} & \textbf{56.04} \\
\bottomrule
\end{tabular*}
\end{table}

\subsection{Analysis of Learned Sink Shifts}\label{sec:verify}

\begin{figure*}[t]
\centering
\includegraphics[width=0.96\textwidth]{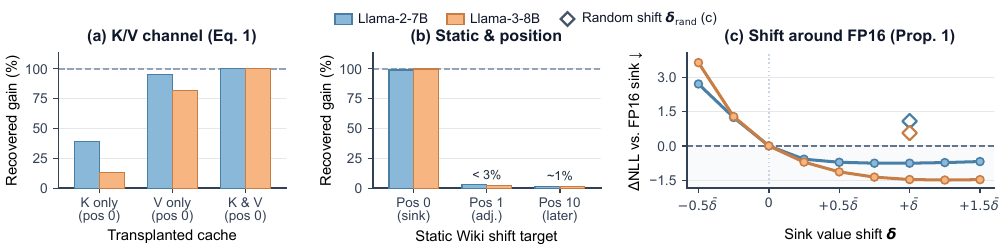}
\caption{\textbf{Cross-corpus causal analysis on 64 C4 windows at W3A3KV3} (95\% CIs in
\cref{app:c4-bridge}).
\textbf{(a)} Transplanting position~0's cached K\&V restores the full gain, driven primarily by
the value cache.
\textbf{(b)} Adding one static WikiText-2 mean shift transfers across corpora only at
position~0, with negligible effect at later positions.
\textbf{(c)} Varying the sink value shift around exact FP16 confirms \cref{prop:subopt}: the
learned direction outperforms FP16, whereas reversing direction or applying equal-norm random
shifts degrades NLL.}
\label{fig:verify}
\end{figure*}

Controlled interventions on 64 held-out C4 windows confirm that \ours{} acts through a static
shift broadcast from position~0 (\cref{fig:verify}; 95\% CIs in \cref{app:c4-bridge}).
Transplanting only position~0's cached K\&V into QuaRot restores 100\% of the log-PPL gain,
with the value cache driving most of the improvement (82--95\%, \cref{fig:verify}a) and keys
playing a secondary gating role (\cref{eq:attn-decomp}). Moreover, a single static mean shift
$\bar{\boldsymbol{\delta}}$ computed from \ours{}'s KL-learned offsets on 16 WikiText-2
windows transfers across corpora to C4 with over 99\% recovery at position~0, compared to
under 3\% at positions~1 or~10 (\cref{fig:verify}b).

These interventions also directly verify both predictions of \cref{prop:subopt} around an exact
FP16 sink ($\boldsymbol{\delta}=\mathbf{0}$, \cref{fig:verify}c). Shifting along the learned
direction to $+\bar{\boldsymbol{\delta}}$ strictly reduces next-token NLL below exact FP16,
whereas reversing the direction ($-\tfrac{1}{2}\bar{\boldsymbol{\delta}}$) degrades NLL far
more steeply than the forward gain, and equal-norm random shifts
($\boldsymbol{\delta}_{\mathrm{rand}}$) consistently degrade NLL. Confirming that this NLL gain
comes from drift cancellation, the broadcast shift $\mathbf{A}_t\bar{\boldsymbol{\delta}}$
exhibits strong negative cosine similarity with downstream drift $\boldsymbol{\eta}_t$ across
layers 2--31, averaging $-0.65$ on Llama-2-7B and $-0.54$ on Llama-3-8B.

\subsection{Ablation Studies}\label{sec:abl}

\Cref{tab:abl} isolates each design choice of \ours{} at W3A3KV3. Attention-input offsets alone
capture most of the perplexity reduction over QuaRot, and adding key and value cache offsets
yields consistent further gains on both models. Optimizing the same offsets via sequential
block-wise MSE~\citep{brecq} lags substantially behind end-to-end KL (and detached layer-wise
MSE collapses), while matching the FP16 teacher outperforms a GPTQ-weight KL reference.
Finally, staying strictly on the native 3-bit integer grid captures over 98.5\% of the
log-perplexity gain of an unconstrained off-grid FP16 shift. Additional ablations and
comparisons with trainable FP16 IntactKV and PrefixQuant appear in
\cref{app:abl,app:alternatives}.

\begin{table}[b]
\centering
\caption{\textbf{\ours{} design ablations at W3A3KV3.} Evaluated at 400 steps across layers $2$
to $L-1$ (best grid-preserving configuration in \textbf{bold}).}
\label{tab:abl}
\footnotesize
\renewcommand\arraystretch{1.02}
\setlength{\tabcolsep}{2.6pt}
\begin{tabular*}{\columnwidth}{@{\extracolsep{\fill}}ll cc@{}}
\toprule
& & \multicolumn{2}{c}{\textbf{WikiText-2 PPL $\downarrow$}} \\
\cmidrule(lr){3-4}
\textbf{Axis} & \textbf{Variant} & Llama-2-7B & Llama-3-8B \\
\midrule
\multirow{3}{*}{Sites}
  & QuaRot (baseline)            & 20.16 & 100.88 \\
  & \quad + attn.\ input         & 7.95  & 12.61 \\
  & \quad \textbf{+ K \& V (\ours{})} & \textbf{7.90} & \textbf{12.50} \\
\midrule
\multirow{2}{*}{Objective}
  & GPTQ KL reference            & 8.03  & 12.81 \\
  & Local block-MSE              & 9.85  & 30.88 \\
\midrule
Off-grid
  & \textit{Continuous FP16}     & \textit{7.77} & \textit{12.09} \\
\bottomrule
\end{tabular*}
\end{table}

\subsection{Calibration and Inference Efficiency}\label{sec:exp-cost}

\ours{} reaches top W3A3KV3 accuracy at a fraction of learned-rotation compute (\cref{tab:cost}).
On Llama-2-7B (same H200, excl.\ GPTQ), calibrating 0.37M offsets takes 4.1 single-GPU minutes,
reducing calibration compute by $2\times$ over DartQuant, $13.5\times$ over SpinQuant, and
$35\times$ over OSTQuant. \ours{} also scales cleanly to 70B where OSTQuant runs out of memory
(\cref{tab:main}), whereas layer-wise ReSpinQuant optimizes 1091M parameters in 43\,min on
H100~\citep{respinquant}. At inference, \ours{} stores $<0.4$\,MB on an 8B model without
additional decode-time operations.

\begin{table}[t]
\centering
\caption{\textbf{Calibration efficiency on Llama-2-7B (H200, W3A3KV3).} Matched official H200
runs (excl.\ GPTQ), reporting both wall-clock minutes (GPU count) and total GPU-minutes.}
\label{tab:cost}
\footnotesize
\renewcommand\arraystretch{1.02}
\setlength{\tabcolsep}{2.4pt}
\begin{tabular*}{\columnwidth}{@{\extracolsep{\fill}}lccccc@{}}
\toprule
\textbf{Method} & Params & Wall (GPUs) & GPU-min & Wiki $\downarrow$ & 0-shot$^9$ $\uparrow$ \\
\midrule
QuaRot    & 0     & 0            & 0     & 20.16 & 40.73 \\
OSTQuant  & 21.7M & 18.0 (8)     & 143.6 & 8.07  & 52.85 \\
SpinQuant & 17.3M & 6.9 (8)      & 55.5  & 9.96  & 48.72 \\
DartQuant & 17.3M & 8.2 (1)      & 8.2   & 22.68 & 40.21 \\
\midrule
\textbf{\ours{}} & \textbf{0.37M} & \textbf{4.1 (1)} & \textbf{4.1} & \textbf{7.91} & \textbf{53.98} \\
\bottomrule
\end{tabular*}
\end{table}

\section{Conclusion}\label{sec:conclusion}

In this paper, we investigated the mechanism behind learned orthogonal rotations in low-bit
post-training quantization of LLMs.
Through bidirectional attribution, we showed that these dense rotations act primarily through
a single nearly constant attention sink, and that displaced discrete codes outperform exact
full-precision sinks by canceling downstream quantization drift.
Based on this insight, we proposed \ours{}, which retains a training-free Hadamard rotation
and learns static per-channel rounding offsets for position~0 on the native integer grid via
output KL divergence.
Across eight LLMs from four families, \ours{} outperformed learned-rotation baselines on most
W3A3KV3 benchmarks, maintained strong W4A4KV4 accuracy, and combined effectively with
smooth-scaling transforms.
It kept all quantized values on standard integer grids without additional decode-time
operations while reducing calibration compute by over an order of magnitude.
Extending learned sink rounding to additional architectures and low-bit serving stacks remains
a promising direction for future work.

\section*{Impact Statement}
This paper presents work whose goal is to advance the field of Machine Learning.
There are many potential societal consequences of our work, none which we feel
must be specifically highlighted here.

\bibliography{refs}
\bibliographystyle{icml2026}

\newpage
\appendix
\onecolumn
\setlength{\textfloatsep}{8pt plus 2pt minus 2pt}
\setlength{\floatsep}{6pt plus 2pt minus 2pt}
\section{Theoretical Proof and Expanded Attribution}\label{app:theory-attr}

\subsection{Proof of Proposition~\ref{prop:subopt}}\label{app:proof}

\begin{proof}
Expanding the quadratic objective~\eqref{eq:fisher} directly yields
\begin{equation*}
  \mathcal{J}(\boldsymbol{\delta})
  = \tfrac{1}{2}\,\mathbb{E}_t\!\left[\|\boldsymbol{\eta}_t\|_{\mathbf{H}_t}^2\right]
    + \mathbf{g}^\top \boldsymbol{\delta}
    + \tfrac{1}{2}\,\boldsymbol{\delta}^\top \mathbf{M}\boldsymbol{\delta}
  = \mathcal{J}(\mathbf{0}) + \mathbf{g}^\top \boldsymbol{\delta} + \tfrac{1}{2}\,\boldsymbol{\delta}^\top \mathbf{M}\boldsymbol{\delta},
\end{equation*}
where $\mathbf{M} = \mathbb{E}_t[\mathbf{A}_t^\top \mathbf{H}_t \mathbf{A}_t] \succeq 0$ and
$\mathbf{g} = \mathbb{E}_t[\mathbf{A}_t^\top \mathbf{H}_t \boldsymbol{\eta}_t]$.
To verify $\mathbf{g} \in \mathrm{range}(\mathbf{M})$, let $\mathbf{u} \in \ker(\mathbf{M})$.
Then $\mathbb{E}_t[\|\mathbf{H}_t^{1/2}\mathbf{A}_t\mathbf{u}\|_2^2] = \mathbf{u}^\top \mathbf{M}\mathbf{u} = 0$,
so $\mathbf{H}_t^{1/2}\mathbf{A}_t\mathbf{u} = \mathbf{0}$ almost surely, which implies
$\mathbf{u}^\top \mathbf{g} = \mathbb{E}_t[(\mathbf{H}_t^{1/2}\mathbf{A}_t\mathbf{u})^\top(\mathbf{H}_t^{1/2}\boldsymbol{\eta}_t)] = 0$.
Therefore $\ker(\mathbf{M}) \subseteq \ker(\mathbf{g}^\top)$, so $\mathbf{g} \in (\ker\mathbf{M})^\perp = \mathrm{range}(\mathbf{M})$.

\emph{Part 1.} Because $\mathcal{J}$ is convex and $\mathbf{g} \in \mathrm{range}(\mathbf{M})$,
the first-order optimality condition $\mathbf{M}\boldsymbol{\delta} + \mathbf{g} = \mathbf{0}$ is
both necessary and sufficient for a global minimum. Consequently, $\boldsymbol{\delta}=\mathbf{0}$ is
optimal if and only if $\mathbf{g}=\mathbf{0}$. When $\mathbf{g}\neq\mathbf{0}$, substituting
$\boldsymbol{\delta}^* = -\mathbf{M}^{\dagger}\mathbf{g}$ (using $\mathbf{M}\mathbf{M}^{\dagger}\mathbf{g}=\mathbf{g}$)
yields $\mathcal{J}(\mathbf{0}) - \mathcal{J}(\boldsymbol{\delta}^*) = \tfrac{1}{2}\mathbf{g}^\top \mathbf{M}^{\dagger}\mathbf{g} > 0$,
which is strictly positive because $\mathbf{M}^{\dagger} \succeq 0$ is strictly positive definite when
restricted to $\mathrm{range}(\mathbf{M})$.

\emph{Part 2.} Let $\boldsymbol{\delta} \in \R^{d_{\mathrm{kv}}}$ satisfy
$\Delta_+ := \mathcal{J}(\mathbf{0}) - \mathcal{J}(\boldsymbol{\delta}) = -\mathbf{g}^\top\boldsymbol{\delta} - \tfrac{1}{2}\boldsymbol{\delta}^\top\mathbf{M}\boldsymbol{\delta} > 0$.
Because $\mathbf{g} \in \mathrm{range}(\mathbf{M}) = (\ker\mathbf{M})^\perp$, we cannot have
$\boldsymbol{\delta} \in \ker(\mathbf{M})$ (otherwise $\mathbf{g}^\top\boldsymbol{\delta}=0$ and
$\Delta_+=0$), so $\mathbf{M}\boldsymbol{\delta} \neq \mathbf{0}$ and
$\boldsymbol{\delta}^\top\mathbf{M}\boldsymbol{\delta} > 0$. Evaluating at $-\boldsymbol{\delta}$ yields
\begin{equation*}
  \mathcal{J}(-\boldsymbol{\delta}) - \mathcal{J}(\mathbf{0})
  = -\mathbf{g}^\top\boldsymbol{\delta} + \tfrac{1}{2}\boldsymbol{\delta}^\top\mathbf{M}\boldsymbol{\delta}
  = \Delta_+ + \boldsymbol{\delta}^\top\mathbf{M}\boldsymbol{\delta} > \Delta_+.
\end{equation*}
Finally, for an isotropic random vector $\boldsymbol{\delta}_{\mathrm{rand}} \in \R^{d_{\mathrm{kv}}}$ with
$\mathbb{E}[\boldsymbol{\delta}_{\mathrm{rand}}]=\mathbf{0}$ and
$\mathbb{E}[\boldsymbol{\delta}_{\mathrm{rand}}\boldsymbol{\delta}_{\mathrm{rand}}^\top] = \frac{\|\boldsymbol{\delta}\|_2^2}{d_{\mathrm{kv}}} I_{d_{\mathrm{kv}}}$,
taking expectations gives
$\mathbb{E}[\mathcal{J}(\boldsymbol{\delta}_{\mathrm{rand}})] - \mathcal{J}(\mathbf{0}) = \tfrac{1}{2}\mathrm{tr}\!\big(\mathbf{M}\,\mathbb{E}[\boldsymbol{\delta}_{\mathrm{rand}}\boldsymbol{\delta}_{\mathrm{rand}}^\top]\big) = \frac{\|\boldsymbol{\delta}\|_2^2}{2 d_{\mathrm{kv}}}\mathrm{tr}(\mathbf{M}) > 0$.
\end{proof}

\subsection{Expanded Bidirectional Attribution}\label{app:attr}

\Cref{tab:app-attr} provides the full bidirectional attribution measurements underlying
\cref{fig:overview}a--b across architectures (Llama-2-7B, Llama-3-8B, Qwen3-8B), bit widths
(W3A3KV3 and W4A4KV4), rotation methods (SpinQuant and OSTQuant), and evaluation corpora
(WikiText-2 and held-out C4).

\paragraph{Construction of $E_H$, $E_L$, and $E_I$.}
For SpinQuant, $H$ is the fixed-Hadamard QuaRot+GPTQ model ($R_1=H, R_2=H$) and $L$ is the
official SpinQuant model trained with the GPTQ recipe ($R_1, R_2$ learned, followed by GPTQ in
$L$'s basis). Replacing only $R_1$ while keeping $R_2=H$ reproduces virtually the full gap: at W3A3KV3,
$E_L$ shifts from 10.00 to 9.96 on Llama-2-7B, 16.52 to 16.49 on Llama-3-8B, and 30.85 to
30.04 on Qwen3-8B. In forward interventions ($H\!\to\!L$), weights stay frozen in $H$'s GPTQ
basis. At selected linear layers and token indices, activations $\mathbf{x}$ are mapped via
$T = R_1^{(H)\top} R_1^{(L)}$, quantized in $L$'s frame, and mapped back via $T^\top$, with
recovered share $(E_H - E_I)/(E_H - E_L)$. In reverse interventions ($L\!\to\!H$), weights
stay frozen in $L$'s own GPTQ basis while selected activations are quantized in $H$'s frame via
$T^\top$, with erased share $(E_I - E_L)/(E_H - E_L)$. For OSTQuant, which combines orthogonal
rotations with per-channel scaling, we apply the reverse ablation directly to the official
checkpoint by mapping selected activations back to Hadamard coordinates without scaling,
normalized by reverting all activation bases ($E_{\text{all}} - E_L$).

\begin{table}[htbp]
\centering
\caption{\textbf{Full bidirectional attribution across models, bit widths, and rotation methods.}
Base perplexities ($H$ and $L$) and log-PPL shares (\%) on WikiText-2 and C4. Positive
\emph{Fwd} indicates recovery toward $L$; positive \emph{Rev} indicates degradation away from
$L$. On Llama-2-7B W3, top-1\% massive delimiter tokens share the broadcast role with
position~0 (reverting all top-1\% spikes erases 91\%, whereas position~0 alone suffices for
90.1\% forward recovery). On Qwen3-8B, OSTQuant's per-channel MLP scaling accounts for
69--70\% of its activation gain, explaining why OSTQuant and \ours{} combine effectively.}
\label{tab:app-attr}
\small
\renewcommand{\arraystretch}{1.12}
\setlength{\tabcolsep}{3.2pt}
\begin{tabular*}{\textwidth}{@{\extracolsep{\fill}}l cc rrrrr rrrrr@{}}
\toprule
& & & \multicolumn{5}{c}{\textbf{Forward ($H \!\to\! L$, \% recovered)}}
& \multicolumn{5}{c}{\textbf{Reverse ($L \!\to\! H$, \% erased)}} \\
\cmidrule(lr){4-8}\cmidrule(lr){9-13}
\textbf{Model (Bits, Split)} & $H$ PPL & $L$ PPL
& Attn & MLP & Pos-0 & Non-0 & FP16$_0$
& Attn & MLP & Pos-0 & Non-0 & FP16$_0$ \\
\midrule
\multicolumn{13}{@{}l}{\textit{SpinQuant}} \\
\quad Llama-2-7B (W3, Wiki) & 20.16 & 9.96  & 103.5 & $-0.9$ & 90.1 & 89.6 & 74.9 & 110.1 & $-1.6$ & 16.5 & 14.0 & $-1.0$ \\
\quad Llama-2-7B (W3, C4)   & 24.18 & 13.41 & 103.8 & $-1.4$ & 90.2 & 99.2 & 81.1 & 118.0 & $-0.4$ &  9.5 & 12.6 & $-8.6$ \\
\quad Llama-3-8B (W3, Wiki) & 100.88 & 16.49 &  99.0 &  1.0  & 93.5 & 19.3 & 54.3 &  97.5 &  0.1   & 77.8 &  4.5 & 22.5 \\
\quad Llama-3-8B (W3, C4)   & 112.45 & 25.55 &  96.9 &  0.9  & 92.1 &  8.3 & 50.0 &  94.5 & $-0.2$ & 87.1 &  3.0 & 27.7 \\
\quad Llama-2-7B (W4, Wiki) &  6.12 &  5.95 & 109.9 & 10.7  & 70.9 & 56.8 & 41.2 & 108.3 &  1.1   & 54.3 & 39.4 & 23.6 \\
\quad Llama-3-8B (W4, Wiki) &  7.89 &  7.36 &  96.6 &  1.4  & 95.5 &  6.3 & 73.1 &  84.3 & $-1.6$ & 82.5 &  1.1 & 22.3 \\
\quad Llama-3-8B (W4, C4)   & 11.25 & 10.79 &  98.7 &  4.9  & 104.0 & 0.0 & 106.8 & 93.6 &  1.4   & 94.1 &  0.4 & $-3.8$ \\
\quad Qwen3-8B (W3, Wiki)   & 53.11 & 30.04 &  98.7 & $-4.4$ & 88.0 & 12.9 &  0.5 &  98.1 & $-0.7$ & 82.4 & 10.4 & 80.8 \\
\quad Qwen3-8B (W3, C4)     & 62.91 & 39.59 &  93.3 & $-3.0$ & 83.6 & 12.0 & $-4.0$ & 103.4 & 0.2 & 89.6 &  9.5 & 92.8 \\
\midrule
\multicolumn{13}{@{}l}{\textit{OSTQuant}} \\
\quad Llama-2-7B (W3, Wiki) &  9.56$^\dagger$ &  8.07 & -- & -- & -- & -- & -- & 93.0 &  9.1 & 27.1 & 18.3 & $-7.1$ \\
\quad Llama-3-8B (W3, Wiki) & 16.23$^\dagger$ & 12.16 & -- & -- & -- & -- & -- & 92.0 &  7.3 & 76.0 &  6.5 & $-12.4$ \\
\quad Llama-3-8B (W3, C4)   & 25.40$^\dagger$ & 18.63 & -- & -- & -- & -- & -- & 92.6 &  7.5 & 85.9 &  2.8 & $-11.1$ \\
\quad Qwen3-8B (W3, Wiki)   & 17.31$^\dagger$ & 14.45 & -- & -- & -- & -- & -- & 32.4 & 69.2 & 13.6 & 17.4 & $-13.2$ \\
\quad Qwen3-8B (W3, C4)     & 25.86$^\dagger$ & 21.78 & -- & -- & -- & -- & -- & 26.1 & 69.7 &  6.6 & 20.9 & $-14.2$ \\
\bottomrule
\end{tabular*}
\vspace{2pt}
\parbox{\textwidth}{\footnotesize $^\dagger$For OSTQuant, the $H$ PPL column reports
perplexity after reverting all activation bases ($E_{\text{all}}$) on the OSTQuant weights.}
\end{table}

\FloatBarrier
\section{Implementation and Deployment Details}\label{app:impl}

\paragraph{Quantization and evaluation protocol.}
All methods follow the unified quantization protocol of SpinQuant and
ReSpinQuant~\citep{spinquant,respinquant}. Weights use symmetric per-channel GPTQ calibrated
on 128 WikiText-2 sequences with fixed clipping, paired with fixed Hadamard rotations
$R_1$--$R_4$~\citep{quarot}. Activations use per-token asymmetric quantization, and KV caches
use head-wise asymmetric quantization with group size equal to the head dimension.
Perplexity is evaluated on WikiText-2 and C4~\citep{raffel} over non-overlapping 2048-token windows without
prepending a special BOS token. Zero-shot accuracy is evaluated with
\texttt{lm-evaluation-harness} 0.4.4~\citep{lmeval}, using \texttt{acc\_norm} on PIQA,
HellaSwag, ARC-e, ARC-c, and OBQA, and \texttt{acc} on BoolQ, SIQA, WinoGrande, and LAMBADA.

\paragraph{Calibration hyperparameters.}
\Cref{tab:impl} lists the default \ours{} hyperparameters used across all eight models and both
bit widths (W3A3KV3 and W4A4KV4). Offsets are calibrated after absorbing the fixed Hadamard
rotations and completing GPTQ weight quantization, keeping all quantized weights and scales
frozen. Multi-seed runs vary only the sampling order of the 800 WikiText-2 calibration windows
while holding the rotation, GPTQ calibration set, and evaluation splits fixed. Models up to
13B calibrate on a single NVIDIA H200 GPU; Llama-2-70B uses identical hyperparameters with
standard multi-GPU model sharding.

\begin{table}[!htbp]
\centering
\caption{\textbf{Default \ours{} calibration hyperparameters.} Identical settings are used
across all eight models and both bit widths.}
\label{tab:impl}
\small
\renewcommand{\arraystretch}{1.05}
\setlength{\tabcolsep}{10pt}
\begin{tabular}{@{}ll@{}}
\toprule
\textbf{Component} & \textbf{Setting} \\
\midrule
Target sites & Position~0 at $\xin$, K cache (post-RoPE/Hadamard), and V cache \\
Layer range & Layers $2$ through $L-1$ ($L-2$ layers; $(L-2)(d+2d_{\mathrm{kv}})$ scalars) \\
Parameterization & $\mathbf{u} = \tanh(\mathbf{p}) \in [-1,1]^d$, initialized at $\mathbf{p}=\mathbf{0}$ \\
Objective & Forward KL divergence with respect to the rotated full-precision model \\
Soft rounding & Annealed sigmoid~\eqref{eq:softround} (stop-grad on $\lfloor \mathbf{y}\rfloor$), $T: 2 \to 40$; hard round at eval \\
Optimizer & Adam, learning rate $0.05$ with cosine decay, batch size $1$ \\
Calibration data & $400$ single-sequence steps from an $800$-window WikiText-2 train pool ($2048$ tokens) \\
\bottomrule
\end{tabular}
\end{table}

\paragraph{Deployment footprint and hardware compatibility.}
Because $\Q(\mathbf{x};\mathbf{u})$ leaves the quantizer's step size $s$ and zero point $z$
unchanged, all quantized activations and KV caches remain on the native $b$-bit integer grid.
During prefill, \ours{} adds one static offset vector to position~0 at each of the three target
sites upon KV-cache insertion in layers $2$ through $L-1$. This requires 0.18M scalar additions
on GQA Llama-3-8B (0.37M on MHA Llama-2-7B), which is below $10^{-7}$ of prefill FLOPs at
length 2048 and occupies under 0.4\,MB in FP16 on Llama-3-8B (0.8\,MB on Llama-2-7B). During autoregressive decoding, position~0 is
read directly from the standard $b$-bit KV cache, so decoding requires no additional offset
operations, mixed-precision exceptions, or custom cache layouts beyond fixed Hadamard
quantization under standard sink-retaining KV-cache policies~\citep{streamingllm}.

\paragraph{Memory-efficient KL reference.}\label{app:ref}
By default, \ours{} distills from the rotated full-precision model so the learned offsets
compensate for both activation and GPTQ weight error. Under tight GPU memory budgets, the
teacher can reuse the student's quantized GPTQ weights with 16-bit activations and KV cache
(\texttt{WqA16KV16}), eliminating the second copy of model weights. As shown in \cref{tab:ref},
this GPTQ reference cuts peak calibration memory by 12.5--15.0\,GiB at identical runtime while
keeping WikiText-2 perplexity within 0.04--0.34 of the full-precision teacher.

\begin{table}[!htbp]
\centering
\caption{\textbf{Full-precision versus GPTQ-weight KL reference.} Same student weights,
calibration seed, and 400-step budget; peak memory is per GPU during calibration.}
\label{tab:ref}
\small
\renewcommand{\arraystretch}{1.05}
\setlength{\tabcolsep}{9pt}
\begin{tabular}{@{}ll cc rr@{}}
\toprule
\textbf{Setting} & \textbf{KL Reference} & Wiki $\downarrow$ & C4 $\downarrow$ & Peak (GiB) & Time (s) \\
\midrule
\multirow{2}{*}{Llama-2-7B W3A3KV3} & GPTQ weights (WqA16KV16) & 8.04 & 10.52 & 24.7 & 248.5 \\
                                    & \textbf{Full precision (default)} & \textbf{7.91} & \textbf{10.36} & 37.2 & 249.2 \\
\multirow{2}{*}{Llama-2-7B W4A4KV4} & GPTQ weights (WqA16KV16) & 5.93 & 7.49 & 24.7 & 249.6 \\
                                    & \textbf{Full precision (default)} & \textbf{5.89} & \textbf{7.47} & 37.2 & 250.1 \\
\midrule
\multirow{2}{*}{Llama-3-8B W3A3KV3} & GPTQ weights (WqA16KV16) & 12.80 & 18.97 & 32.2 & 269.0 \\
                                    & \textbf{Full precision (default)} & \textbf{12.46} & \textbf{18.60} & 47.2 & 271.7 \\
\multirow{2}{*}{Llama-3-8B W4A4KV4} & GPTQ weights (WqA16KV16) & 7.33 & 10.66 & 32.2 & 269.6 \\
                                    & \textbf{Full precision (default)} & \textbf{7.28} & \textbf{10.62} & 47.2 & 271.4 \\
\bottomrule
\end{tabular}
\end{table}

\FloatBarrier
\section{Extended Benchmark Results and Generalization}\label{app:ext}

\subsection{Out-of-Domain C4 Perplexity}\label{app:c4}

\Cref{tab:c4-full} reports out-of-domain C4 perplexity across all eight models at W3A3KV3 and
W4A4KV4 under the unified no-BOS protocol. Across all 1B--13B models at both bit widths and on
Llama-2-70B at W3A3KV3 (\cref{app:70b}), \ours{} improves C4 perplexity over both fixed
Hadamard (QuaRot) and matched exact position-0 KV preservation (IntactKV). Composability on C4 mirrors WikiText-2 (\cref{tab:compose}). Stacking \ours{} onto SpinQuant
matches \texttt{QuaRot+\ours{}} at W3A3KV3 (10.38, 18.71, and 24.30 vs.\ 10.35, 18.62, and
23.78 across Llama-2-7B, Llama-3-8B, and Qwen3-8B). The same redundancy holds at W4A4KV4 (7.47
and 10.60 vs.\ 7.47 and 10.64). In contrast, stacking \ours{} onto smooth-scaling OSTQuant
lowers C4 perplexity from 10.66 to 9.91 on Llama-2-7B, from 18.63 to 16.72 on Llama-3-8B, and
from 21.78 to 21.09 on Qwen3-8B.

\begin{table}[htbp]
\centering
\caption{\textbf{Out-of-domain C4 perplexity ($\downarrow$) across all eight models at W3A3KV3
and W4A4KV4.} Evaluated under the unified no-BOS protocol (three-seed mean for \ours{} on
1B--13B; single seed on 70B). Matched IntactKV preserves position~0's KV cache in FP16 on the
identical QuaRot+GPTQ backbone.}
\label{tab:c4-full}
\small
\renewcommand{\arraystretch}{1.12}
\setlength{\tabcolsep}{4.0pt}
\begin{tabular*}{\textwidth}{@{\extracolsep{\fill}}l cccccccc@{}}
\toprule
\textbf{Method} & \textbf{L3.2-1B} & \textbf{L3.2-3B} & \textbf{L3-8B} & \textbf{L2-7B} & \textbf{L2-13B} & \textbf{L2-70B} & \textbf{Qwen3-8B} & \textbf{Mistral-7B} \\
\midrule
\multicolumn{9}{@{}l}{\textit{W3A3KV3}} \\
\quad QuaRot             & 780.09 & 180.62 & 112.45 & 24.18 & 15.46 & 7.96 & 62.91 & 14.60 \\
\quad IntactKV (matched) & 764.32 & 172.70 & 111.41 & 23.63 & 15.00 & 7.94 & 60.89 & 14.61 \\
\quad \textbf{\ours{} (ours)} & \textbf{54.26} & \textbf{23.41} & \textbf{18.62} & \textbf{10.35} & \textbf{8.93} & \textbf{7.06} & \textbf{23.78} & \textbf{10.99} \\
\midrule
\multicolumn{9}{@{}l}{\textit{W4A4KV4}} \\
\quad QuaRot             & 19.52 & 13.69 & 11.25 & 7.62 & 6.98 & 5.85 & 15.02 & 8.38 \\
\quad IntactKV (matched) & 19.43 & 13.67 & 11.25 & 7.61 & 6.97 & 5.85 & 14.99 & 8.38 \\
\quad \textbf{\ours{} (ours)} & \textbf{16.95} & \textbf{12.49} & \textbf{10.64} & \textbf{7.47} & \textbf{6.87} & 5.88$^\dagger$ & \textbf{14.74} & \textbf{8.37} \\
\bottomrule
\end{tabular*}
\vspace{2pt}
\parbox{\textwidth}{\footnotesize $^\dagger$With a gentler schedule (lr $=0.02$, 200 steps),
Llama-2-70B W4A4KV4 attains 3.72 Wiki and 5.85 C4 perplexity (\cref{tab:70b-diag}).}
\end{table}

\subsection{Generative Math Reasoning (GSM8K)}\label{app:gsm8k}

To evaluate \ours{} on multi-step autoregressive generation with KV-cache reuse,
\cref{tab:gsm8k} reports 5-shot GSM8K~\citep{gsm8k} exact-match accuracy across all 1{,}319
test problems at W3A3KV3 and W4A4KV4 (greedy decoding under \texttt{lm-evaluation-harness}
0.4.4). During generation, \ours{} applies its static position-0 offsets once during prefill,
leaving decoding identical to fixed Hadamard quantization. At W3A3KV3, QuaRot and SpinQuant
collapse near zero on Qwen3-8B (0.00--0.08\% strict), whereas standalone \ours{} reaches
16.22\% strict and leads all single-method baselines on both models. Consistent with
\cref{tab:compose}, stacking \ours{} onto OSTQuant nearly doubles Qwen3-8B accuracy to 29.72\%
strict and lifts Llama-3-8B to 3.94\%. At W4A4KV4, standalone \ours{} outperforms both QuaRot
and SpinQuant on both models (+3.79 strict points on Qwen3-8B; +0.45--2.04 on Llama-3-8B).
Stacking \ours{} onto OSTQuant achieves the highest Qwen3-8B score (82.56\% strict), and
OSTQuant and \ours{} lie within one standard error on Llama-3-8B.

\begin{table}[htbp]
\centering
\caption{\textbf{5-shot generative math reasoning on GSM8K at W3A3KV3 and W4A4KV4.}
Exact-match accuracy (\%, $\uparrow$) $\pm$ standard error across all 1{,}319 test problems
under both strict-match and flexible-extract scoring (greedy decoding; best quantized result
per block and column in \textbf{bold}).}
\label{tab:gsm8k}
\small
\renewcommand{\arraystretch}{1.10}
\setlength{\tabcolsep}{9pt}
\begin{tabular}{@{}l cc cc@{}}
\toprule
& \multicolumn{2}{c}{\textbf{Qwen3-8B}} & \multicolumn{2}{c}{\textbf{Llama-3-8B}} \\
\cmidrule(lr){2-3}\cmidrule(lr){4-5}
\textbf{Method} & Strict $\uparrow$ & Flexible $\uparrow$ & Strict $\uparrow$ & Flexible $\uparrow$ \\
\midrule
FloatingPoint & 87.04{\scriptsize$\pm$0.93} & 87.34{\scriptsize$\pm$0.92} & 51.25{\scriptsize$\pm$1.38} & 51.48{\scriptsize$\pm$1.38} \\
\midrule
\multicolumn{5}{@{}l}{\textit{W3A3KV3}} \\
\quad QuaRot & 0.00{\scriptsize$\pm$0.00} & 0.99{\scriptsize$\pm$0.27} & 0.38{\scriptsize$\pm$0.17} & 1.29{\scriptsize$\pm$0.31} \\
\quad SpinQuant & 0.08{\scriptsize$\pm$0.08} & 1.67{\scriptsize$\pm$0.35} & 1.97{\scriptsize$\pm$0.38} & 2.58{\scriptsize$\pm$0.44} \\
\quad OSTQuant & 15.39{\scriptsize$\pm$0.99} & 16.76{\scriptsize$\pm$1.03} & 2.65{\scriptsize$\pm$0.44} & 2.88{\scriptsize$\pm$0.46} \\
\quad \ours{} (ours) & 16.22{\scriptsize$\pm$1.02} & 17.36{\scriptsize$\pm$1.04} & 3.03{\scriptsize$\pm$0.47} & 3.26{\scriptsize$\pm$0.49} \\
\quad OSTQuant + \ours{} & \textbf{29.72}{\scriptsize$\pm$1.26} & \textbf{30.25}{\scriptsize$\pm$1.27} & \textbf{3.94}{\scriptsize$\pm$0.54} & \textbf{4.17}{\scriptsize$\pm$0.55} \\
\midrule
\multicolumn{5}{@{}l}{\textit{W4A4KV4}} \\
\quad QuaRot & 77.03{\scriptsize$\pm$1.16} & 74.91{\scriptsize$\pm$1.19} & 27.60{\scriptsize$\pm$1.23} & 27.75{\scriptsize$\pm$1.23} \\
\quad SpinQuant & 77.03{\scriptsize$\pm$1.16} & 77.10{\scriptsize$\pm$1.16} & 29.19{\scriptsize$\pm$1.25} & 29.64{\scriptsize$\pm$1.26} \\
\quad OSTQuant & 81.58{\scriptsize$\pm$1.07} & 81.80{\scriptsize$\pm$1.06} & \textbf{30.86}{\scriptsize$\pm$1.27} & \textbf{31.31}{\scriptsize$\pm$1.28} \\
\quad \ours{} (ours) & 80.82{\scriptsize$\pm$1.08} & 80.89{\scriptsize$\pm$1.08} & 29.64{\scriptsize$\pm$1.26} & 30.17{\scriptsize$\pm$1.26} \\
\quad OSTQuant + \ours{} & \textbf{82.56}{\scriptsize$\pm$1.05} & \textbf{82.64}{\scriptsize$\pm$1.04} & 30.10{\scriptsize$\pm$1.26} & 30.10{\scriptsize$\pm$1.26} \\
\bottomrule
\end{tabular}
\end{table}

\subsection{Prefix-Protocol and Context-Length Transfer}\label{app:transfer}

Because position~0 locks onto a nearly input-invariant vector from layer~2 onward
(\cref{sec:const}), static offsets calibrated once on 2048-token unprefixed text transfer
directly across prefix protocols and longer contexts (\cref{tab:transfer}). Applying default
no-BOS offsets zero-shot to \texttt{<BOS>}-prefixed inputs preserves nearly the full W3A3KV3
gain, and BOS-calibrated offsets transfer back to unprefixed text with matching nine-task
zero-shot accuracy (53.70 on Llama-2-7B; 51.52 on Llama-3-8B). In contrast, keeping only
position~0's KV cache in FP16 under 3-bit weights and inputs leaves perplexity near QuaRot
under both protocols, confirming that recovery arises from canceling downstream drift rather
than eliminating KV-cache rounding noise. Offsets calibrated at 2048 tokens also extrapolate
without recalibration to full native context lengths (4096 on Llama-2-7B; 8192 on Llama-3-8B)
at both bit widths.

\begin{table}[htbp]
\centering
\caption{\textbf{Zero-shot deployment transfer across prefix protocols and context lengths.}
Top: W3A3KV3 perplexity ($\downarrow$) without and with a prepended \texttt{<BOS>} token on
identical QuaRot+GPTQ weights. Bottom: WikiText-2 perplexity ($\downarrow$) when
2048-calibrated offsets are evaluated zero-shot at full native context length (4096 on
Llama-2-7B; 8192 on Llama-3-8B).}
\label{tab:transfer}
\small
\renewcommand{\arraystretch}{1.12}
\setlength{\tabcolsep}{4.5pt}
\begin{tabular*}{\textwidth}{@{\extracolsep{\fill}}l cccc cccc@{}}
\toprule
& \multicolumn{4}{c}{\textbf{Llama-2-7B}} & \multicolumn{4}{c}{\textbf{Llama-3-8B}} \\
\cmidrule(lr){2-5}\cmidrule(lr){6-9}
& \multicolumn{2}{c}{no-BOS} & \multicolumn{2}{c}{w/ \texttt{<BOS>}} & \multicolumn{2}{c}{no-BOS} & \multicolumn{2}{c}{w/ \texttt{<BOS>}} \\
\cmidrule(lr){2-3}\cmidrule(lr){4-5}\cmidrule(lr){6-7}\cmidrule(lr){8-9}
\textbf{Prefix-Protocol Transfer (W3A3KV3)} & Wiki & C4 & Wiki & C4 & Wiki & C4 & Wiki & C4 \\
\midrule
QuaRot (baseline) & 20.16 & 24.18 & 19.18 & 24.29 & 100.88 & 112.45 & 108.03 & 118.01 \\
FP16 pos~0 KV cache (3-bit weights) & 19.54 & 23.63 & 18.43 & 23.67 & 102.13 & 111.41 & 101.57 & 113.12 \\
\textbf{\ours{} (no-BOS cal., default)} & \textbf{7.91} & \textbf{10.37} & 8.03 & 10.38 & \textbf{12.47} & \textbf{18.64} & 12.68 & 18.91 \\
\ours{} (BOS cal.) & 7.98 & -- & \textbf{7.87} & \textbf{10.37} & 12.76 & -- & \textbf{12.65} & \textbf{18.84} \\
\midrule\addlinespace[3pt]
& \multicolumn{2}{c}{W3A3KV3} & \multicolumn{2}{c}{W4A4KV4} & \multicolumn{2}{c}{W3A3KV3} & \multicolumn{2}{c}{W4A4KV4} \\
\cmidrule(lr){2-3}\cmidrule(lr){4-5}\cmidrule(lr){6-7}\cmidrule(lr){8-9}
\textbf{Context-Length Extrapolation (Wiki $\downarrow$)} & 2048 & 4096 & 2048 & 4096 & 2048 & 8192 & 2048 & 8192 \\
\midrule
QuaRot (baseline) & 20.16 & 18.40 & 6.12 & 5.70 & 100.88 & 84.21 & 7.89 & 7.04 \\
\textbf{\ours{} (2048-cal., zero-shot)} & \textbf{7.91} & \textbf{7.39} & \textbf{5.90} & \textbf{5.51} & \textbf{12.47} & \textbf{11.27} & \textbf{7.28} & \textbf{6.57} \\
\bottomrule
\end{tabular*}
\end{table}

\subsection{Llama-2-70B Unified-Protocol Evaluation}\label{app:70b}

\Cref{tab:70b-diag} compares Llama-2-70B baselines on the identical GPTQ backbone under both
no-BOS and \texttt{<BOS>} evaluation protocols. At W3A3KV3, \ours{} surpasses matched
exact-KV preservation on WikiText-2, C4, and nine-task zero-shot accuracy under both protocols,
and achieves lower perplexity than official SpinQuant on both corpora (4.84/7.06 vs.\
5.25/7.41). Default no-BOS calibration also transfers more reliably across protocols than BOS
calibration. At W4A4KV4, QuaRot already sits within 0.44 perplexity of FP16 (3.76 vs.\ 3.32) and exact FP16
sink preservation shifts perplexity by only 0.001, indicating negligible sink-aligned drift
($\mathbf{g}\approx\mathbf{0}$). Matching this small-drift regime with a gentler step size
(lr $=0.02$, 200 steps) further lowers WikiText-2 perplexity to 3.72 and holds C4 at 5.85.

\begin{table}[htbp]
\centering
\caption{\textbf{Llama-2-70B unified-protocol evaluation at W3A3KV3 and W4A4KV4.} All rows
share the same GPTQ backbone and \texttt{lm-evaluation-harness} evaluation setup (best per
block and column in \textbf{bold}).}
\label{tab:70b-diag}
\small
\renewcommand{\arraystretch}{1.12}
\setlength{\tabcolsep}{11pt}
\begin{tabular}{@{}l cc cc@{}}
\toprule
& \multicolumn{2}{c}{\textbf{PPL $\downarrow$ (no-BOS)}} & \multicolumn{2}{c}{\textbf{0-shot$^9$ $\uparrow$}} \\
\cmidrule(lr){2-3}\cmidrule(lr){4-5}
\textbf{Method (Llama-2-70B)} & Wiki & C4 & no-BOS & BOS \\
\midrule
\multicolumn{5}{@{}l}{\textit{W3A3KV3}} \\
\quad QuaRot                   & 5.77 & 7.96 & 61.26 & 60.63 \\
\quad IntactKV (matched)       & 5.76 & 7.94 & 62.01 & 60.65 \\
\quad SpinQuant (official)     & 5.25 & 7.41 & \textbf{63.11} & 62.38 \\
\quad \textbf{\ours{} (default)} & \textbf{4.84} & \textbf{7.06} & 62.63 & \textbf{62.41} \\
\quad \ours{} (BOS cal.)       & 4.92 & 7.12 & 60.56 & 60.60 \\
\midrule
\multicolumn{5}{@{}l}{\textit{W4A4KV4}} \\
\quad QuaRot                   & 3.76 & 5.85 & 70.28 & -- \\
\quad IntactKV (matched)       & 3.76 & 5.85 & \textbf{70.39} & -- \\
\quad \ours{} (default, s0/s1) & 3.75 / 3.74 & 5.88 / 5.89 & 69.71 / 69.48 & -- \\
\quad \ours{} (lr\,0.02, 200)  & \textbf{3.72} & \textbf{5.85} & 69.56 & -- \\
\bottomrule
\end{tabular}
\end{table}

\subsection{Calibration Seed Stability}\label{app:seeds}

\Cref{tab:seeds} reports mean and standard deviation across three calibration seeds on all
seven 1B--13B models (Llama-2-70B uses a single seed). Across architectures and bit widths,
standard deviations stay at or below $0.3$ perplexity points and $0.5$ zero-shot percentage
points.

\begin{table}[htbp]
\centering
\caption{\textbf{Calibration stability of \ours{}.} Mean $\pm$ standard deviation over three
calibration seeds for WikiText-2 perplexity ($\downarrow$) and nine-task zero-shot accuracy
($\uparrow$).}
\label{tab:seeds}
\small
\renewcommand{\arraystretch}{1.12}
\setlength{\tabcolsep}{11pt}
\begin{tabular}{@{}l cc cc@{}}
\toprule
& \multicolumn{2}{c}{\textbf{W3A3KV3}} & \multicolumn{2}{c}{\textbf{W4A4KV4}} \\
\cmidrule(lr){2-3}\cmidrule(lr){4-5}
\textbf{Model} & Wiki $\downarrow$ & 0-shot$^9$ $\uparrow$ & Wiki $\downarrow$ & 0-shot$^9$ $\uparrow$ \\
\midrule
Llama-3.2-1B    & 39.30{\scriptsize$\pm$0.3} & 37.6{\scriptsize$\pm$0.3} & 12.57{\scriptsize$\pm$0.0} & 49.9{\scriptsize$\pm$0.1} \\
Llama-3.2-3B    & 15.87{\scriptsize$\pm$0.1} & 46.6{\scriptsize$\pm$0.5} &  9.00{\scriptsize$\pm$0.0} & 59.6{\scriptsize$\pm$0.1} \\
Llama-2-7B      &  7.91{\scriptsize$\pm$0.0} & 54.0{\scriptsize$\pm$0.0} &  5.89{\scriptsize$\pm$0.0} & 62.3{\scriptsize$\pm$0.1} \\
Llama-3-8B      & 12.48{\scriptsize$\pm$0.0} & 52.0{\scriptsize$\pm$0.5} &  7.29{\scriptsize$\pm$0.0} & 65.2{\scriptsize$\pm$0.3} \\
Llama-2-13B     &  6.50{\scriptsize$\pm$0.0} & 58.1{\scriptsize$\pm$0.0} &  5.21{\scriptsize$\pm$0.0} & 65.8{\scriptsize$\pm$0.1} \\
Qwen3-8B        & 15.63{\scriptsize$\pm$0.1} & 52.5{\scriptsize$\pm$0.2} & 10.01{\scriptsize$\pm$0.0} & 65.4{\scriptsize$\pm$0.1} \\
Mistral-7B-v0.3 &  7.46{\scriptsize$\pm$0.0} & 57.9{\scriptsize$\pm$0.1} &  5.68{\scriptsize$\pm$0.0} & 66.3{\scriptsize$\pm$0.2} \\
\bottomrule
\end{tabular}
\end{table}

\FloatBarrier
\subsection{Full Per-Task Zero-Shot Breakdown}\label{app:zs}

\Cref{tab:zs-full} lists the per-task zero-shot accuracy of \ours{} across all eight models
and both bit widths, corresponding to the nine-task averages in \cref{tab:main,tab:gen}.

\begin{table}[htbp]
\centering
\caption{\textbf{Per-task zero-shot accuracy of \ours{}.} Evaluated with
\texttt{lm-evaluation-harness} 0.4.4 (\texttt{acc\_norm} for PIQA, HellaSwag, ARC-e, ARC-c,
and OBQA; \texttt{acc} otherwise). Mean over three calibration seeds; Llama-2-70B uses a single
seed.}
\label{tab:zs-full}
\small
\renewcommand{\arraystretch}{1.10}
\setlength{\tabcolsep}{3.5pt}
\begin{tabular*}{\textwidth}{@{\extracolsep{\fill}}l ccccccccc c@{}}
\toprule
\textbf{Model} & \textbf{BoolQ} & \textbf{PIQA} & \textbf{SIQA} & \textbf{HellaS.} & \textbf{WinoG.} & \textbf{ARC-e} & \textbf{ARC-c} & \textbf{OBQA} & \textbf{LAMB.} & \textbf{Avg.} \\
\midrule
\multicolumn{11}{@{}l}{\textit{W3A3KV3}} \\
\quad Llama-3.2-1B    & 56.44 & 56.46 & 35.30 & 34.00 & 50.28 & 36.71 & 24.20 & 26.73 & 17.89 & \textbf{37.56} \\
\quad Llama-3.2-3B    & 59.54 & 64.98 & 38.50 & 50.85 & 52.07 & 50.86 & 29.66 & 31.40 & 41.50 & \textbf{46.60} \\
\quad Llama-3-8B      & 67.03 & 67.30 & 39.83 & 59.95 & 56.77 & 54.00 & 33.90 & 34.87 & 54.06 & \textbf{51.97} \\
\quad Llama-2-7B      & 67.40 & 71.84 & 40.23 & 63.03 & 57.96 & 58.07 & 33.08 & 34.73 & 59.53 & \textbf{53.98} \\
\quad Llama-2-13B     & 73.84 & 73.29 & 41.56 & 69.03 & 60.12 & 63.52 & 37.77 & 37.33 & 66.73 & \textbf{58.13} \\
\quad Llama-2-70B     & 77.68 & 76.66 & 41.30 & 76.12 & 62.35 & 71.97 & 48.29 & 38.40 & 70.87 & \textbf{62.63} \\
\quad Qwen3-8B        & 71.12 & 67.88 & 41.78 & 56.93 & 57.93 & 61.20 & 39.25 & 35.33 & 41.17 & \textbf{52.51} \\
\quad Mistral-7B-v0.3 & 72.50 & 74.23 & 41.25 & 69.66 & 60.35 & 66.02 & 39.87 & 36.80 & 60.73 & \textbf{57.93} \\
\midrule
\multicolumn{11}{@{}l}{\textit{W4A4KV4}} \\
\quad Llama-3.2-1B    & 57.34 & 69.41 & 40.26 & 56.78 & 53.30 & 54.78 & 32.71 & 33.93 & 50.77 & \textbf{49.92} \\
\quad Llama-3.2-3B    & 68.18 & 76.08 & 44.11 & 69.96 & 63.43 & 66.92 & 41.89 & 40.53 & 65.19 & \textbf{59.59} \\
\quad Llama-3-8B      & 78.76 & 78.31 & 45.38 & 76.33 & 68.75 & 76.09 & 49.18 & 42.47 & 71.61 & \textbf{65.21} \\
\quad Llama-2-7B      & 74.48 & 77.24 & 44.06 & 73.63 & 66.43 & 71.44 & 42.92 & 39.40 & 70.98 & \textbf{62.29} \\
\quad Llama-2-13B     & 80.23 & 78.80 & 45.56 & 77.31 & 69.14 & 74.89 & 48.15 & 43.40 & 74.29 & \textbf{65.75} \\
\quad Llama-2-70B     & 81.28 & 81.28 & 47.34 & 80.89 & 74.90 & 79.84 & 56.40 & 47.80 & 77.66 & \textbf{69.71} \\
\quad Qwen3-8B        & 85.08 & 76.80 & 49.10 & 72.61 & 68.51 & 79.35 & 54.58 & 41.20 & 61.67 & \textbf{65.43} \\
\quad Mistral-7B-v0.3 & 80.58 & 80.85 & 45.43 & 78.72 & 70.35 & 76.19 & 49.15 & 42.47 & 72.88 & \textbf{66.29} \\
\bottomrule
\end{tabular*}
\end{table}

\FloatBarrier
\section{Causal Verification Details}\label{app:c4-bridge}

\Cref{tab:c4-bridge} lists the full numerical results and 95\% bootstrap confidence intervals
(2{,}000 window resamples) underlying \cref{fig:verify}a--b on 64 held-out C4 windows. The static mean shift $\bar{\boldsymbol{\delta}}$ is computed from \ours{}'s KL-learned
offsets on 16 disjoint WikiText-2 training windows and transferred zero-shot to C4. Across both models, transplanting position~0's K\&V
cache recovers 100\% of \ours{}'s gain, and adding $\bar{\boldsymbol{\delta}}$ to position~0
recovers 99.0\%--99.7\%. Adding the same static shift to position~1 or position~10 recovers at
most 2.9\%, with 95\% confidence intervals crossing zero at position~1. Direction controls at
position~0 confirm \cref{prop:subopt}: equal-norm random shifts increase NLL by over 1.05 nats,
and sign reversal increases NLL by $2.6\text{--}7.3\times$ the original gain.

\begin{table}[htbp]
\centering
\caption{\textbf{Cross-corpus causal K/V verification on 64 held-out C4 windows (W3A3KV3).}
Recovery is normalized by the QuaRot-to-\ours{} NLL gain ($0.823$ nats on Llama-2-7B; $1.769$
nats on Llama-3-8B). $\Delta$NLL reports mean and 95\% bootstrap CI relative to QuaRot.}
\label{tab:c4-bridge}
\small
\renewcommand{\arraystretch}{1.12}
\setlength{\tabcolsep}{4.0pt}
\begin{tabular*}{\textwidth}{@{\extracolsep{\fill}}l rrc rrc@{}}
\toprule
& \multicolumn{3}{c}{\textbf{Llama-2-7B}} & \multicolumn{3}{c}{\textbf{Llama-3-8B}} \\
\cmidrule(lr){2-4}\cmidrule(lr){5-7}
\textbf{Intervention (64 C4 windows)} & PPL $\downarrow$ & Rec.\ (\%) & $\Delta$NLL [95\% CI] & PPL $\downarrow$ & Rec.\ (\%) & $\Delta$NLL [95\% CI] \\
\midrule
QuaRot (baseline) & 21.06 & 0.0 & $0.000$ & 92.62 & 0.0 & $0.000$ \\
\textbf{\ours{} (full)} & \textbf{9.25} & \textbf{100.0} & $-0.823$ [$-0.872$, $-0.775$] & \textbf{15.80} & \textbf{100.0} & $-1.769$ [$-1.826$, $-1.708$] \\
\midrule
Pos~0 K only & 15.27 & 39.1 & $-0.321$ [$-0.344$, $-0.298$] & 73.20 & 13.3 & $-0.235$ [$-0.275$, $-0.194$] \\
Pos~0 V only & 9.62 & 95.2 & $-0.783$ [$-0.830$, $-0.737$] & 21.84 & 81.7 & $-1.445$ [$-1.493$, $-1.394$] \\
Pos~0 K \& V & 9.25 & 100.0 & $-0.823$ [$-0.872$, $-0.775$] & 15.80 & 100.0 & $-1.769$ [$-1.826$, $-1.708$] \\
Static Wiki-train mean $\to$ pos~0 & 9.32 & 99.0 & $-0.815$ [$-0.864$, $-0.765$] & 15.88 & 99.7 & $-1.763$ [$-1.819$, $-1.704$] \\
\midrule
Non-sink: static mean $\to$ pos~1 & 20.57 & 2.9 & $-0.024$ [$-0.057$, $+0.002$] & 89.24 & 2.1 & $-0.037$ [$-0.108$, $+0.013$] \\
Non-sink: static mean $\to$ pos~10 & 20.84 & 1.3 & $-0.011$ [$-0.021$, $-0.002$] & 90.71 & 1.2 & $-0.021$ [$-0.043$, $+0.001$] \\
Non-sink: transplant pos~10 K \& V & 20.90 & 0.9 & $-0.008$ [$-0.016$, $+0.001$] & 92.14 & 0.3 & $-0.005$ [$-0.026$, $+0.018$] \\
\midrule
Equal-norm random KV (pos~0) & 60.32 & $-127.8$ & $+1.052$ [$+0.989$, $+1.122$] & 291.79 & $-64.9$ & $+1.147$ [$+1.084$, $+1.216$] \\
Sign-reversed ($-\bar{\boldsymbol{\delta}}$, pos~0) & 8{,}698 & $-731.8$ & $+6.023$ [$+5.821$, $+6.248$] & 8{,}920 & $-258.2$ & $+4.568$ [$+4.364$, $+4.749$] \\
\bottomrule
\end{tabular*}
\end{table}

\Cref{tab:fp16-sweep} reports the exact-FP16-referenced value-shift sweep underlying
\cref{fig:verify}c, where $\boldsymbol{\delta}=\mathbf{0}$ sets position~0's cached value to
its exact FP16 state while keeping K and all other tokens quantized. Across layers
$2\text{--}31$, the broadcast shift $\mathbf{A}_t\bar{\boldsymbol{\delta}}$ anti-aligns with
downstream attention-output drift $\boldsymbol{\eta}_t$, attaining layer-mean cosine similarity
$-0.653$ on Llama-2-7B and $-0.536$ on Llama-3-8B.

\begin{table}[htbp]
\centering
\caption{\textbf{Exact-FP16-referenced V-only shift sweep on 64 C4 windows (W3A3KV3).}
Position~0's value is set to $\mathbf{v}_0^{\mathrm{FP}} + \boldsymbol{\delta}$, with
$\Delta$NLL measured relative to exact FP16 ($\boldsymbol{\delta}=\mathbf{0}$; 95\% bootstrap
CI in brackets).}
\label{tab:fp16-sweep}
\small
\renewcommand{\arraystretch}{1.12}
\setlength{\tabcolsep}{7pt}
\begin{tabular}{@{}l rc rc@{}}
\toprule
& \multicolumn{2}{c}{\textbf{Llama-2-7B}} & \multicolumn{2}{c}{\textbf{Llama-3-8B}} \\
\cmidrule(lr){2-3}\cmidrule(lr){4-5}
\textbf{Value shift $\boldsymbol{\delta}$ (V-only)} & PPL $\downarrow$ & $\Delta$NLL vs.\ FP16 [95\% CI] & PPL $\downarrow$ & $\Delta$NLL vs.\ FP16 [95\% CI] \\
\midrule
$-1.00\,\bar{\boldsymbol{\delta}}$ & 3{,}753 & $+5.211$ [$+5.033$, $+5.407$] & 94{,}928 & $+6.917$ [$+6.763$, $+7.060$] \\
$-0.50\,\bar{\boldsymbol{\delta}}$ & 307.2 & $+2.708$ [$+2.583$, $+2.848$] & 3{,}585 & $+3.640$ [$+3.514$, $+3.761$] \\
$-0.25\,\bar{\boldsymbol{\delta}}$ & 70.86 & $+1.241$ [$+1.174$, $+1.313$] & 338.8 & $+1.281$ [$+1.217$, $+1.349$] \\
$\phantom{+}0.00$ (exact FP16) & 20.48 & $0.000$ & 94.09 & $0.000$ \\
$+0.25\,\bar{\boldsymbol{\delta}}$ & 11.44 & $-0.582$ [$-0.619$, $-0.546$] & 46.28 & $-0.710$ [$-0.746$, $-0.675$] \\
$+0.50\,\bar{\boldsymbol{\delta}}$ & 10.01 & $-0.716$ [$-0.758$, $-0.676$] & 30.22 & $-1.136$ [$-1.183$, $-1.091$] \\
$+0.75\,\bar{\boldsymbol{\delta}}$ &  9.61 & $-0.757$ [$-0.801$, $-0.713$] & 24.02 & $-1.365$ [$-1.417$, $-1.313$] \\
$+1.00\,\bar{\boldsymbol{\delta}}$ (\ours{} mean) & \textbf{9.61} & $-0.757$ [$-0.800$, $-0.715$] & 21.62 & $-1.471$ [$-1.525$, $-1.415$] \\
$+1.25\,\bar{\boldsymbol{\delta}}$ &  9.87 & $-0.730$ [$-0.773$, $-0.688$] & \textbf{21.11} & $-1.494$ [$-1.550$, $-1.438$] \\
$+1.50\,\bar{\boldsymbol{\delta}}$ & 10.32 & $-0.686$ [$-0.729$, $-0.645$] & 21.50 & $-1.476$ [$-1.531$, $-1.418$] \\
\midrule
Random ($\|\boldsymbol{\delta}\|_2=\|\bar{\boldsymbol{\delta}}\|_2$) & 60.35 & $+1.081$ [$+1.015$, $+1.150$] & 165.2 & $+0.563$ [$+0.511$, $+0.616$] \\
\bottomrule
\end{tabular}
\end{table}

\FloatBarrier
\section{Design Ablations and Alternative Designs}\label{app:design}

\subsection{Design-Choice and Hyperparameter Sweeps}\label{app:abl}

\Cref{tab:app-abl} evaluates how the calibration objective, rounding relaxation, calibration
order, layer range, and step budget affect W3A3KV3 perplexity on Llama-2-7B and Llama-3-8B.
Each sweep varies one factor around the default configuration in \cref{tab:impl} (4.2 and
4.6 GPU-minutes on Llama-2-7B and Llama-3-8B), reporting validation NLL changes on 16
WikiText-2 validation windows alongside WikiText-2 and C4 test perplexities.

\begin{table}[htbp]
\centering
\caption{\textbf{Validation and cross-corpus design ablations at W3A3KV3.} $\Delta$Val denotes
the change in WikiText-2 validation NLL (nats, $\downarrow$) relative to the default
configuration in each sweep; Wiki and C4 report test perplexity ($\downarrow$).}
\label{tab:app-abl}
\small
\renewcommand{\arraystretch}{1.12}
\setlength{\tabcolsep}{4.5pt}
\begin{tabular*}{\textwidth}{@{\extracolsep{\fill}}ll ccc ccc@{}}
\toprule
& & \multicolumn{3}{c}{\textbf{Llama-2-7B}} & \multicolumn{3}{c}{\textbf{Llama-3-8B}} \\
\cmidrule(lr){3-5}\cmidrule(lr){6-8}
\textbf{Factor} & \textbf{Variant} & $\Delta$Val $\downarrow$ & Wiki $\downarrow$ & C4 $\downarrow$ & $\Delta$Val $\downarrow$ & Wiki $\downarrow$ & C4 $\downarrow$ \\
\midrule
\textbf{Default} & \textbf{Forward KL, soft round, post-GPTQ, L2--31, 400 steps} & \textbf{0.000} & \textbf{7.90} & \textbf{10.36} & \textbf{0.000} & \textbf{12.46} & \textbf{18.57} \\
\midrule
\multirow{4}{*}{Objective}
  & Cross-entropy (CE) & $-0.055$ & 7.43 & 11.18 & $-0.023$ & 12.24 & 19.63 \\
  & Reverse KL & $+0.061$ & 8.39 & 10.77 & $+0.150$ & 14.14 & 20.36 \\
  & Jensen--Shannon & $+0.029$ & 8.08 & 10.49 & $+0.080$ & 13.39 & 19.53 \\
  & Temperature-2 KL ($T{=}2$) & $+0.042$ & 8.22 & 10.65 & $+0.106$ & 13.68 & 20.01 \\
\midrule
\multirow{4}{*}{\makecell[l]{Relaxation \&\\hyperparams}}
  & Straight-through estimator (STE) & $+0.008$ & 7.98 & 10.50 & $+0.014$ & 12.59 & 18.75 \\
  & Two-level bound ($\mathbf{u}\in[-0.5,0.5]^d$) & $+0.010$ & 7.93 & 10.41 & $+0.012$ & 12.61 & 18.67 \\
  & Learning rate $0.02$ & $+0.010$ & 7.96 & 10.41 & $+0.012$ & 12.58 & 18.59 \\
  & Final temperature $T_{\mathrm{end}}{=}160$ & $+0.004$ & 7.90 & 10.38 & $+0.011$ & 12.53 & 18.66 \\
\midrule
GPTQ order & Learn offsets before GPTQ & $+0.037$ & 8.29 & 10.82 & $+0.088$ & 13.56 & 20.08 \\
\midrule
\multirow{4}{*}{Layer range}
  & Layers $0$--$31$ & $-0.008$ & 7.83 & 10.35 & $-0.009$ & 12.38 & 18.46 \\
  & Layers $1$--$31$ & $+0.000$ & 7.83 & 10.28 & $+0.009$ & 12.50 & 18.60 \\
  & Layers $2$--$7$ & $+0.056$ & 8.33 & 10.77 & $+0.193$ & 15.06 & 22.06 \\
  & Layers $8$--$31$ & $+0.173$ & 9.57 & 12.82 & $+0.485$ & 20.53 & 31.88 \\
\midrule
\multirow{2}{*}{Step budget}
  & 200 steps (2.1 / 2.3 GPU-min) & $+0.012$ & 8.01 & 10.49 & $+0.022$ & 12.81 & 18.99 \\
  & 800 steps (8.5 / 9.0 GPU-min) & $-0.007$ & 7.80 & 10.29 & $-0.014$ & 12.26 & 18.37 \\
\bottomrule
\end{tabular*}
\end{table}

\paragraph{Objective and relaxation.}
Forward KL generalizes best across corpora: cross-entropy overfits WikiText-2 and degrades C4
perplexity by 5.7--8.0\%, whereas reverse KL, Jensen--Shannon, and temperature-scaled KL
underperform on both corpora. Annealed soft rounding beats the straight-through estimator on
both corpora, and switching from soft to exact hard rounding at $T=40$ alters validation NLL by
under 0.001 nats. Results remain stable across learning-rate and final-temperature changes
(within 0.012 nats). Restricting offsets to $[-0.5,0.5]^d$ captures most of the recovery, and
the full $[-1,1]^d$ range adds a consistent margin. Across channels, most learned offsets stay
well inside $[-1,1]$: median $|\mathbf{u}|$ is 0.34 on Llama-2-7B and 0.23 on Llama-3-8B, with
under 0.5\% of coordinates above 0.9 and none above 0.99. In total, 17--23\% of attention-input
channels and 38--42\% of K/V channels shift to a neighboring integer code.

\paragraph{Calibration order, layer range, and budget.}
Calibrating offsets after GPTQ lowers C4 perplexity by 4.4--8.1\% relative to pre-GPTQ
calibration because post-GPTQ offsets directly cancel weight-quantization drift. Both early
(2--7) and deeper (8--31) layers are needed for full recovery; extending static offsets into
the text-dependent first two layers (0--1) changes validation NLL by under 0.009 nats. Finally,
400 steps captures nearly the full gain, and doubling to 800 steps trims perplexity by a
further 0.09--0.22 at twice the compute budget.

\FloatBarrier
\subsection{Comparison with Alternative Sink and Prefix Designs}\label{app:alternatives}

\Cref{tab:app-alt} compares \ours{} against closely related sink, local-MSE, and prefix designs
at W3A3KV3. All non-PrefixQuant rows share the identical QuaRot+GPTQ backbone and 400-step
budget, isolating the effects of grid preservation, fixed-prefix caching, and global
supervision.

\paragraph{Grid preservation and off-grid oracle.}
Staying strictly on the native 3-bit integer grid (\ours{}) recovers over 98.5\% of the
log-perplexity gain of unconstrained continuous FP16 offsets on the same three sites. It avoids
mixed-precision cache exceptions and matches continuous FP16 zero-shot accuracy on Llama-2-7B
(53.98 vs.\ 53.96).

\paragraph{Trainable FP16 sink KV.}
Calibrating FP16 position-0 KV states across all layers $0\text{--}(L-1)$ on
\texttt{<BOS>}-prefixed sequences~\citep{intactkv} overfits early layers to the prefix token.
Under the matched budget, it trails \ours{} by 2.0--7.5 zero-shot points (51.97 vs.\ 53.98 on
Llama-2-7B; 44.45 vs.\ 51.97 on Llama-3-8B) and collapses to 69.98 Wiki / 96.04 C4 on
unprefixed Llama-3-8B text. By acting only after layer-2 lock-in without a fixed prefix,
\ours{} avoids this collapse on the native 3-bit grid.

\paragraph{Local reconstruction and PrefixQuant baselines.}
Optimizing identical offsets with detached layer-wise attention-output MSE diverges, and
sequential block-wise MSE~\citep{brecq} lags forward KL by 3.7--13.1 zero-shot points,
confirming the global-objective prediction of \cref{prop:subopt}. Training-free official
PrefixQuant (\texttt{ep=0}, online prefix KV) yields higher perplexity than \ours{} at both
W3A3KV3 (\cref{tab:app-alt}) and W4A4KV4 (6.04 vs.\ 5.89 Wiki on Llama-2-7B; 7.55 vs.\ 7.29 on
Llama-3-8B). PrefixQuant's 20-epoch variant (\texttt{ep=20}) performs full-weight block-wise
fine-tuning of all model weights and quantization scales under a much larger optimization
budget; despite updating all weights, it still yields higher C4 perplexity than frozen-weight
\ours{} on Llama-2-7B (10.66 vs.\ 10.35).

\begin{table}[!htbp]
\centering
\caption{\textbf{Comparison with alternative sink, local-MSE, and prefix designs at
W3A3KV3.} All non-PrefixQuant rows share the identical QuaRot+GPTQ backbone and 400-step
calibration budget. WikiText-2 and C4 perplexity ($\downarrow$) and nine-task zero-shot
average ($\uparrow$) are evaluated under the unified protocol (\texttt{<BOS>} for
BOS-calibrated IntactKV).}
\label{tab:app-alt}
\small
\renewcommand{\arraystretch}{1.12}
\setlength{\tabcolsep}{4.0pt}
\begin{tabular*}{\textwidth}{@{\extracolsep{\fill}}ll ccc ccc@{}}
\toprule
& & \multicolumn{3}{c}{\textbf{Llama-2-7B}} & \multicolumn{3}{c}{\textbf{Llama-3-8B}} \\
\cmidrule(lr){3-5}\cmidrule(lr){6-8}
\textbf{Method / Variant} & \textbf{Deployment Constraint} & Wiki $\downarrow$ & C4 $\downarrow$ & 0-shot$^9$ $\uparrow$ & Wiki $\downarrow$ & C4 $\downarrow$ & 0-shot$^9$ $\uparrow$ \\
\midrule
\multicolumn{8}{@{}l}{\textit{Native 3-bit grid (frozen weights)}} \\
\quad QuaRot (baseline) & Native 3-bit grid & 20.16 & 24.18 & 40.73 & 100.88 & 112.45 & 33.38 \\
\quad \textbf{\ours{} (ours)} & Native 3-bit grid & 7.91 & 10.35 & 53.98 & 12.48 & 18.62 & 51.97 \\
\quad \ours{} (K\&V only, no $\xin$) & Native 3-bit grid & 7.93 & 10.33 & 54.53 & 13.17 & 19.27 & 50.92 \\
\quad Local attn-MSE (detached) & Native 3-bit grid & 281.81 & 414.93 & 30.79 & 612.95 & 866.62 & 30.61 \\
\quad Local block-MSE (BRECQ) & Native 3-bit grid & 9.85 & 12.14 & 50.27 & 30.88 & 41.48 & 38.86 \\
\midrule
\multicolumn{8}{@{}l}{\textit{Off-grid and FP16 controls}} \\
\quad IntactKV+Cal$^\dagger$ & FP16 KV + \texttt{<BOS>} & 8.04 & 10.65 & 51.97 & 12.19 & 18.27 & 44.45 \\
\quad Continuous FP16 offset (all 3 sites) & Off-grid FP16 & 7.77 & 10.23 & 53.96 & 12.09 & 18.06 & 52.81 \\
\midrule
\multicolumn{8}{@{}l}{\textit{PrefixQuant baselines}} \\
\quad PrefixQuant (official, \texttt{ep=0}) & +Online prefix KV & 9.63 & 11.54 & 54.71 & 21.10 & 26.71 & 48.27 \\
\quad PrefixQuant (official, \texttt{ep=20}) & +Prefix + 20-ep full FT & 7.49 & 10.66 & 57.64 & 11.08 & 17.53 & 57.10 \\
\bottomrule
\end{tabular*}
\vspace{2pt}
\parbox{\textwidth}{\footnotesize $^\dagger$Official protocol with \texttt{<BOS>}; without
\texttt{<BOS>}, IntactKV+Cal collapses to $69.98$ Wiki / $96.04$ C4 on Llama-3-8B.}
\end{table}

\end{document}